%% file: main.tex
\documentclass[10pt,twocolumn,letterpaper]{article}

\usepackage[pagenumbers]{cvpr} 

\input{preamble}

\definecolor{cvprblue}{rgb}{0.21,0.49,0.74}
\usepackage[pagebackref,breaklinks,colorlinks,allcolors=cvprblue]{hyperref}
\usepackage{booktabs}
\usepackage{colortbl}
\usepackage{pifont}
\usepackage{float}

\def\confName{CVPR}
\def\confYear{2027}

\title{GeoStitch: One Geometry to Stitch Them All}

\author{
Yihua Li$^{1,2}$\quad
Mingyang Song$^{1}$\quad
Yuanwen Yue$^{1}$\quad
Hyojun Go$^{1}$\quad
Konrad Schindler$^{1}$\quad
Zixiang Zhao$^{1}$\thanks{Corresponding author: \texttt{zixiang.zhao@ethz.ch}.}\\[1.5mm]
$^{1}$ETH Z\"urich\quad
$^{2}$University of Z\"urich\\[1.5mm]
{\small Project page: \url{https://geostitch.github.io}}
}
\begin{document}
\maketitle

\begin{strip}
\vspace{-4em}
\centering
\includegraphics[width=\linewidth]{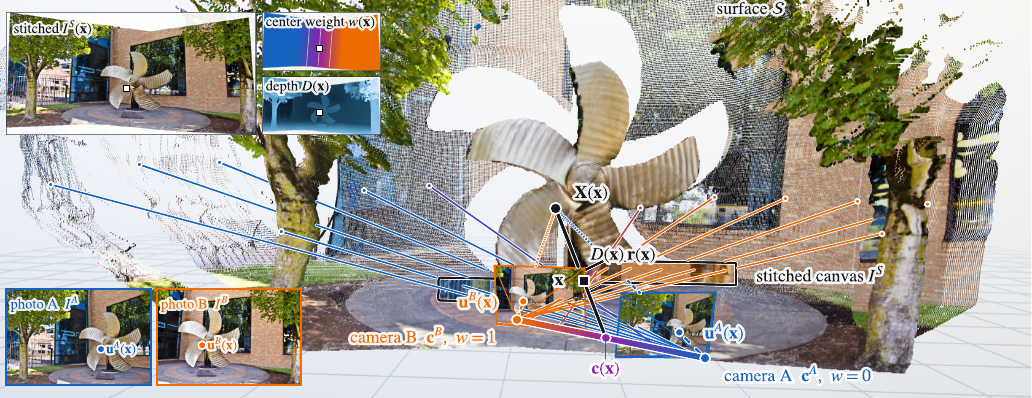}
\captionsetup{hypcap=false}
\captionof{figure}{
\textbf{GeoStitch stitches in 3D.}
From geometric priors of two overlapping views, GeoStitch infers their cameras and scene geometry in one feed-forward pass and renders the stitched frame from this 3D scene through a multi-perspective canvas, instead of warping the photos in 2D. Shown is the stitched frame lifted to 3D, the surface $\mathcal S$: each canvas pixel $\mathbf x$ casts a ray from its own center $\mathbf c(\mathbf x)$, placed by the center weight $w$ between camera A ($w=0$) and camera B ($w=1$), which meets $\mathcal S$ at $\mathbf X(\mathbf x)$; $I^S(\mathbf x)$ reads its color where $\mathbf X(\mathbf x)$ projects in the photos, $\mathbf u^A(\mathbf x)$ and $\mathbf u^B(\mathbf x)$. Insets: inputs, stitched frame, depth $D$, center weight $w$
(Sec.~\ref{sec:mpsc}).}
\captionsetup{hypcap=true}
\label{fig:teaser}
\end{strip}

\input{sec/0_abstract}
\input{sec/1_intro}
\input{sec/2_related_work}
\input{sec/3_method}
\input{sec/4_experiments}

\input{sec/5_conclusion}

{
    \small
    \bibliographystyle{ieeenat_fullname}
    \bibliography{main}
}

\input{sec/X_suppl_arxiv}

\end{document}

%% file: preamble.tex
\usepackage{cuted}



%% file: sec/0_abstract.tex
\begin{abstract}
Image and video stitching methods align overlapping views with 2D warps.
Because the displacement between two perspective views depends on the camera pose and the depth of every point, a 2D warp can align
parallax only by bending the image, which leaves curved lines, broken structures and ghosting.
We present GeoStitch, which stitches in 3D instead and renders the stitched frame from the scene itself.
Since a single virtual viewpoint exposes background that neither camera observed, we render through a Multi-Perspective Scene Canvas
(MPSC), in which every pixel has its own center of projection between the two cameras and shows only what they observed.
The cameras and depth start from the priors of a 3D foundation model, whose residual errors make the two views disagree on the canvas,
so the disagreement itself measures the errors without ground truth.
Our Spatiotemporal Geometric Cascade Fixer (SGCF) is a feed-forward network that measures this disagreement and corrects the cameras
and the depth from coarse to fine, each stage comparing the views rendered through the current geometry.
For videos, temporal blocks gather the same evidence from neighboring frames at the same scene points, so one model stitches both image pairs and videos. GeoStitch achieves state-of-the-art results on both image and video stitching, surpassing the best prior methods by 3.73\,dB on UDIS-D and by an average of 4.01\,dB on StabStitch-D. Zero-shot evaluations on four datasets and on multi-camera videos with up to six views further demonstrate its impressive generalization ability.
\end{abstract}

%% file: sec/1_intro.tex
\section{Introduction}
\label{sec:intro}

Image stitching merges photographs with overlapping fields of view into one wider picture~\cite{szeliski2006image}, and video stitching does the same for video streams; both serve panoramic photography, virtual reality and
immersive content creation. When the views share one center of projection, a homography relates them, and matched features~\cite{lowe2004distinctive} suffice to guide alignment~\cite{brown2007automatic}. Handheld capture rarely keeps this center fixed, and the overlap then exhibits parallax that no single
homography explains.

\begin{figure}[t]
    \centering
    \includegraphics[width=0.95\linewidth]{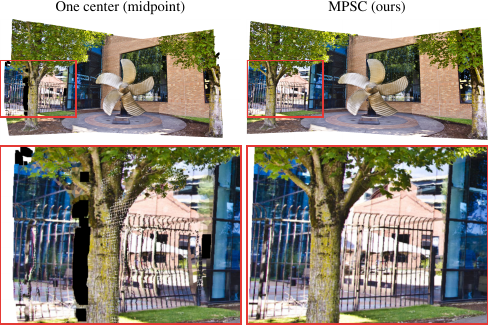}
\caption{\textbf{MPSC avoids holes.} Same pair and geometry rendered from the cameras' midpoint (left) and with MPSC (right). Black: surface unseen by both cameras (1.0\% vs.\ none). From the midpoint, the tree visible only to camera A shifts against the fence, exposing it (bottom); MPSC renders it from A's center.}
    \label{fig:fix_hole}
\end{figure}

Most methods therefore enrich the 2D warp, letting it vary across the image through local homographies or elastic
terms~\cite{zaragoza2013apap,li2018ela}, or predict it with
networks~\cite{nie2023udis2,jin2025pixelstitch,mei2026unistitch}.
In all of them, where a pixel of one view appears in the other is a function of image position. This displacement, however, is set by the relative camera pose and the depth of every point, so a 2D warp aligns the overlap only by bending what it cannot represent, which appears as curved lines, broken structures and ghosting.
Video stitching couples such warps over time~\cite{nie2024stabstitch,nie2025stabstitchpp,ifergane2026mvis}, yet each frame's warp still absorbs its own errors, so the warps jitter and stability has to be imposed by smoothing them. Reconstructing the scene in 3D avoids the 2D mappings~\cite{lin2016seamless}, but requires per-video optimization.

These limitations point to where stitching is solved rather than to how the warp is parameterized.
3D foundation models now recover cameras and dense geometry from images and videos in a feed-forward
manner~\cite{wang2025vggt,wang2025cut3r,lin2026depthanything3}, but their estimates are close rather than exact, and the residual errors still produce ghosting when the views are merged. We find that correcting these errors in 3D, rather than compensating them with a 2D warp, removes the misalignment without distorting the scene: an update of the camera pose, the focal length or the depth moves the image content only as multi-view geometry allows, so the scene keeps its structure and both views stay consistent with one geometry.


We therefore cast stitching as 3D scene inference.
A single virtual viewpoint would expose background that neither camera observed, so GeoStitch renders the stitched frame through the Multi-Perspective Scene Canvas (MPSC), in which every pixel has its own center of projection between the two cameras and shows only what they observed (Fig.~\ref{fig:fix_hole}). The cameras and depth start from the priors of a 3D foundation model~\cite{lin2026depthanything3}; where these are wrong, the two views disagree on the canvas, and the disagreement can be measured without ground truth.
Our Spatiotemporal Geometric Cascade Fixer (SGCF) measures it and corrects the geometry from coarse to fine in a single feed-forward pass: at every stage, a network compares the two views rendered through the current geometry, aided by a dense matcher~\cite{edstedt2025romav2}, and converts the misalignment into camera and depth updates through the closed-form motion of each unknown. For videos, temporal blocks gather the evidence of neighboring frames at the same scene points, and an image pair is the one-frame case of the same model. Spatial and temporal consistency thus both follow from one corrected geometry.

In summary, we make the following contributions.
\begin{itemize}
  \item GeoStitch, a feed-forward model that casts image and video stitching as 3D scene inference, with SGCF correcting camera
        and geometry priors across views and frames.
  \item MPSC, a canvas whose pixels each have their own center of projection, which keeps the stitched frame within what the cameras
        observed and gives the two views a common domain in which their disagreement is measured.
  \item State-of-the-art results on both image and video stitching with a single model, and zero-shot generalization to unseen
        datasets and multi-camera videos.
\end{itemize}

%% file: sec/2_related_work.tex
\begin{figure*}[t]
  \centering
  \includegraphics[width=0.95\linewidth]{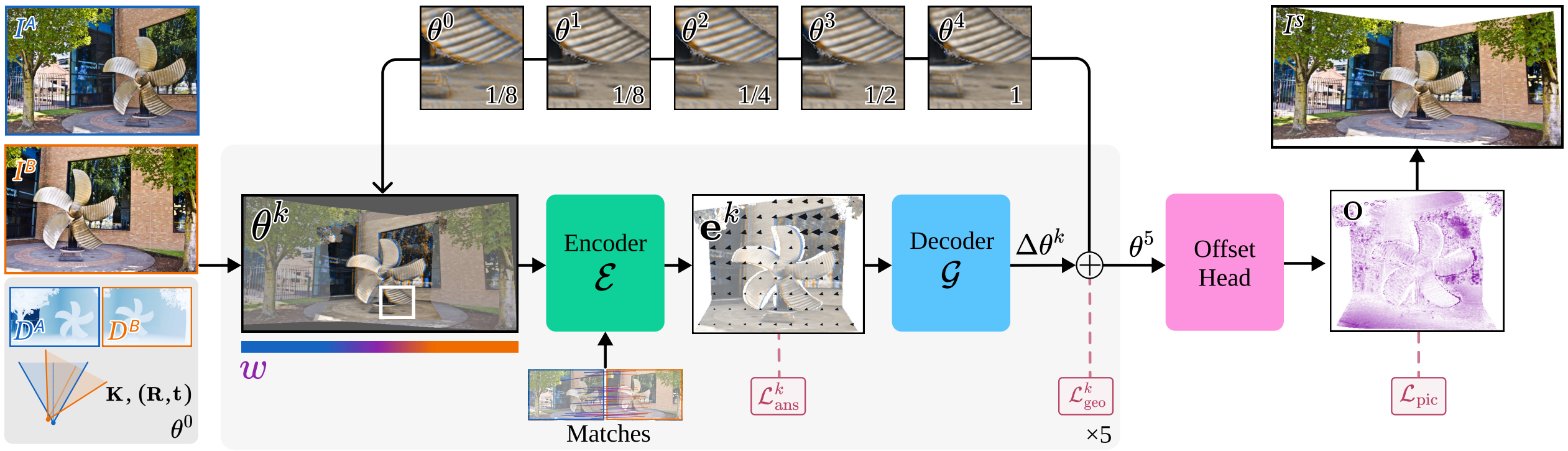}
  \caption{\textbf{Overview of GeoStitch.} From photographs $I^A, I^B$ and geometric priors $\theta^0$, the Multi-Perspective Scene Canvas renders both views with a center weight $w$; in five stages (gray box), $\mathcal{E}$ compares the rendering at $\theta^k$ with the matches and answers with $\mathbf{e}^k$, which $\mathcal{G}$ converts into a step $\Delta\theta^k$, and the Offset Head corrects per pixel with $\mathbf{o}$ to give the stitched frame $I^S$. Without ground truth, one photometric error trains each part where it acts: $\mathcal{L}^k_\mathrm{ans}$ on the answer, $\mathcal{L}^k_\mathrm{geo}$ on the updated geometry, and $\mathcal{L}_\mathrm{pic}$ on the final picture.}
  \label{fig:pipeline}
\end{figure*}

\section{Related Work}
\label{sec:related_work}

\noindent\textbf{Image and video stitching.}
Classical image stitching aligns the views with a global homography from SIFT matches~\cite{lowe2004distinctive,brown2007automatic} and handles parallax with local homographies or elastic
warps~\cite{gao2011dual,zaragoza2013apap,li2018ela} and seam cutting~\cite{gao2013seam,zhang2014parallax}.
Learning-based methods predict such warps from image
features~\cite{nie2021udis,nie2022multigrid,nie2023udis2,mei2025dunhuang,nie2026ropstitch,mei2026unistitch,jin2025pixelstitch}, and recent ones add depth supervision~\cite{jiang2025dsfn} or camera-guided projection~\cite{zhu2026pano360}.
Video stitching couples the warps over time~\cite{perazzi2015panoramic,nie2024stabstitch,nie2025stabstitchpp} or processes each
video with camera-path optimization~\cite{guo2016joint,nie2018dynamic}, windowed homography fitting~\cite{ifergane2026mvis}, or 3D reconstruction~\cite{lin2016seamless}.

\noindent\textbf{Projection models.}
The stitched result is commonly rendered on the image plane of one input~\cite{szeliski2006image,zaragoza2013apap,nie2023udis2}, and shape-preserving warps reduce its projective distortion~\cite{chang2014sphp,lin2015aanap}. Other methods render from an intermediate viewpoint~\cite{lin2016seamless} or project both views onto a middle or optimized
plane~\cite{nie2025stabstitchpp,jin2025pixelstitch,mei2026unistitch,nie2026ropstitch}, and when a viewpoint moves in 3D, the background it exposes is filled by learned inpainting~\cite{shih2020photography}. Multi-perspective images let the center of projection vary across the image~\cite{yu2004framework}, as in plane-sweep stitching, with one viewpoint per column of the rectified overlap~\cite{kang2004seamless}.

\noindent\textbf{Feedforward 3D Models.}
3D foundation models recover cameras and dense geometry from images and videos in a feed-forward
manner~\cite{wang2024dust3r,leroy2024mast3r,wang2025vggt,wang2025cut3r,lin2026depthanything3}.
Global alignment and video-specific optimization refine such estimates for each
scene~\cite{wang2024dust3r,luo2020consistent,kopf2021robust,zhang2025monst3r,li2025megasam}, while feed-forward video depth models
keep depth consistent over time without optimization~\cite{chen2025videodepthanything}.
Learned refinement predicts displacement updates from correlations~\cite{teed2020raft} or combines networks with
differentiable pose estimation and bundle adjustment~\cite{tang2019banet,teed2020deepv2d,teed2021droidslam}.

%% file: sec/3_method.tex
\section{Method}
\label{sec:method}

Given two frame sequences $\mathcal{I}=\{(I^A_t, I^B_t)\}_{t=1}^T$, captured by cameras A and B with partially overlapping fields of view ($T=1$ for an image pair), we seek a stitched frame $I^S_t$ for each $t$. Rather than warping in 2D, we cast this as 3D scene inference (overview in Fig.~\ref{fig:pipeline}), which geometrically constrains the correspondence between the two cameras.

\subsection{Multi-Perspective Scene Canvas}
\label{sec:mpsc}
A 3D formulation alone is not sufficient, since a single virtual viewpoint is offset from at least one camera and can expose background that neither camera observed. We therefore give up the single center of projection and propose the Multi-Perspective Scene Canvas (MPSC), inspired by~\cite{kang2004seamless, yu2004framework}, in which each pixel has its own center of projection, varying continuously along the baseline (Fig.~\ref{fig:teaser}).

We first define MPSC under ideal geometry (detailed in \cref{sec:supp_mpsc}).
At each time step we assume known the rigid transformation $(\mathbf{R}_t,\mathbf{t}_t)$ mapping points from the frame of camera A to that of camera B, the intrinsics $\mathbf{K}^A_t,\mathbf{K}^B_t$, whose focal lengths are fixed over a video, and the 3D points of both views in the frame of camera A, whose union $\mathcal{S}_t$ forms one surface.

\noindent\textbf{Canvas rays and surface.}
Let $\mathbf{x}\in\mathbb{R}^2$ be a canvas pixel in the pixel coordinates of $\mathbf{K}^A_t$, extended beyond the image border, with homogeneous form $\tilde{\mathbf{x}}$. All pixels share one viewing orientation, rotated halfway from camera A toward camera B, but each pixel's ray starts from its own center on the baseline between $\mathbf{c}^A=\mathbf{0}$ and $\mathbf{c}^B_t=-\mathbf{R}_t^\top\mathbf{t}_t$:
\begin{equation}\label{eq:canvas_ray}
    \mathbf{c}_t(\mathbf{x})=w_t(\mathbf{x})\,\mathbf{c}^B_t,\quad
\mathbf{r}_t(\mathbf{x})=(\mathbf{R}_t^{1/2})^\top(\mathbf{K}^A_t)^{-1}\tilde{\mathbf{x}},
\end{equation}
where $\mathbf{R}_t^{1/2}=\exp(\tfrac{1}{2}\log\mathbf{R}_t)$ and the center weight $w_t(\mathbf{x})\in[0,1]$, derived below, sets where this center lies on the baseline. Each pixel shows the first point $\mathbf{X}_t(\mathbf{x})$ of $\mathcal{S}_t$ along its own ray, at depth $D_t(\mathbf{x})$ along the canvas optical axis:
\begin{equation}\label{eq:canvas_surface}
    \mathbf{X}_t(\mathbf{x})=\mathbf{c}_t(\mathbf{x})+D_t(\mathbf{x})\,\mathbf{r}_t(\mathbf{x}).
\end{equation}

\noindent\textbf{Canvas values from projections.} Each point $\mathbf{X}_t(\mathbf{x})$ is projected into both views by the perspective projection $\pi$:
\begin{equation}\label{eq:back_proj}
\begin{aligned}
\mathbf{u}^A_t(\mathbf{x})=\pi\big(\mathbf{K}^A_t\mathbf{X}_t(\mathbf{x})\big),\\
\mathbf{u}^B_t(\mathbf{x})=\pi\big(\mathbf{K}^B_t(\mathbf{R}_t\mathbf{X}_t(\mathbf{x})+\mathbf{t}_t)\big).
\end{aligned}
\end{equation}
The pixel then takes its color $I^S_t(\mathbf{x})=I^{s}_t\big(\mathbf{u}^{s}_t(\mathbf{x})\big)$ from a view $s=s_t(\mathbf{x})\in\{A,B\}$ in which $\mathbf{X}_t(\mathbf{x})$ is visible; such a view exists, as every point of $\mathcal{S}_t$ was observed by at least one camera. Where $\mathbf{X}_t(\mathbf{x})$ is visible in both views, either choice samples the same 3D point and, under brightness constancy, the same color, so ghosting cannot occur.

\noindent\textbf{Center weight.} When a pixel's center coincides with a camera's, its projection into that camera (Eq.~\eqref{eq:back_proj}) is a homography of $\mathbf{x}$, independent of depth and hence free of parallax. Such a pixel exposes no unobserved surface and is not distorted by depth errors. We therefore keep each camera's own region at that camera's center, with $w_t=0$ for A and $w_t=1$ for B, and let $w_t$ slide between them only across the overlap, where both cameras observe the scene. The slide runs along the unit vector $\mathbf{n}_t$ from the centroid of A's own region on the canvas to that of B's, over the extent $[\tau^0_t,\tau^1_t]$ of the overlap along $\mathbf{n}_t$:
\begin{equation}\label{eq:center_weight}
    w_t(\mathbf{x})=\operatorname{clip}\!\Big(\frac{\mathbf{n}_t^\top\mathbf{x}-\tau^0_t}{\tau^1_t-\tau^0_t},\,0,\,1\Big).
\end{equation}
Because $w_t$ changes along one direction only, each of its iso-lines is seen from a single center, so straight structures along an iso-line remain straight. 

\noindent\textbf{From ideal to practice.} In practice, the cameras and the surface are known only as geometric priors, which a 3D foundation model, here DA3~\cite{lin2026depthanything3}, predicts from the photographs, and the canvas is built from them (\cref{sec:supp_projection}).. These priors are imperfect, so $\mathbf{u}^A_t$ and $\mathbf{u}^B_t$ no longer observe the same scene point, and the disagreement shows in the stitched frame $I^S_t$ as broken structures and duplicated content in the overlap (Fig.~\ref{fig:ablation_qualitative}, Tab.~\ref{tab:ablation}).

\subsection{Spatiotemporal Geometric Cascade Fixer}
\label{sec:sgc}
Since the two photographs agree across the overlap wherever the geometry is right, the disagreement of Sec.~\ref{sec:mpsc} is both what we must remove and what we can measure without ground truth. The Spatiotemporal Geometric Cascade Fixer (SGCF, Fig.~\ref{fig:pipeline}) corrects the geometry $\theta=(\mathbf{R},\mathbf{t},\mathbf{K}^A,\mathbf{K}^B,D)$, i.e., the cameras and the canvas depth. Starting from the priors $\theta^0$, a geometric cascade updates $\theta$, and a residual 2D correction then accounts per pixel for what the geometry cannot express; both are trained by one image error. We describe one frame pair and drop $t$.

\noindent\textbf{Geometric cascade.} SGCF corrects $\theta$ over five stages $k=0,\dots,4$ from coarse to fine, each measuring the misalignment on the canvas, where it is visible, rather than registering 3D points. At stage $k$, an encoder $\mathcal E$ compares the two photographs rendered through $\theta^k$, aided by RoMa's frozen matches~\cite{edstedt2025romav2}, and answers with a canvas displacement
\begin{equation}\label{eq:answer}
  \mathbf e^k=\mathcal E\big(I^A(\mathbf u^A_{\theta^k}),\,I^B(\mathbf u^B_{\theta^k})\big),
\end{equation}
where $\mathbf u_\theta$ are the lookups of Eq.~\eqref{eq:back_proj} under $\theta$. The answer $\mathbf e^k$ states that the scene point A shows at the canvas pixel $\mathbf x$ should appear in B at $\mathbf x+\mathbf e^k$.

\begin{figure}[t]
  \centering
  \begin{subfigure}{\linewidth}
    \centering
    \includegraphics[width=\linewidth]{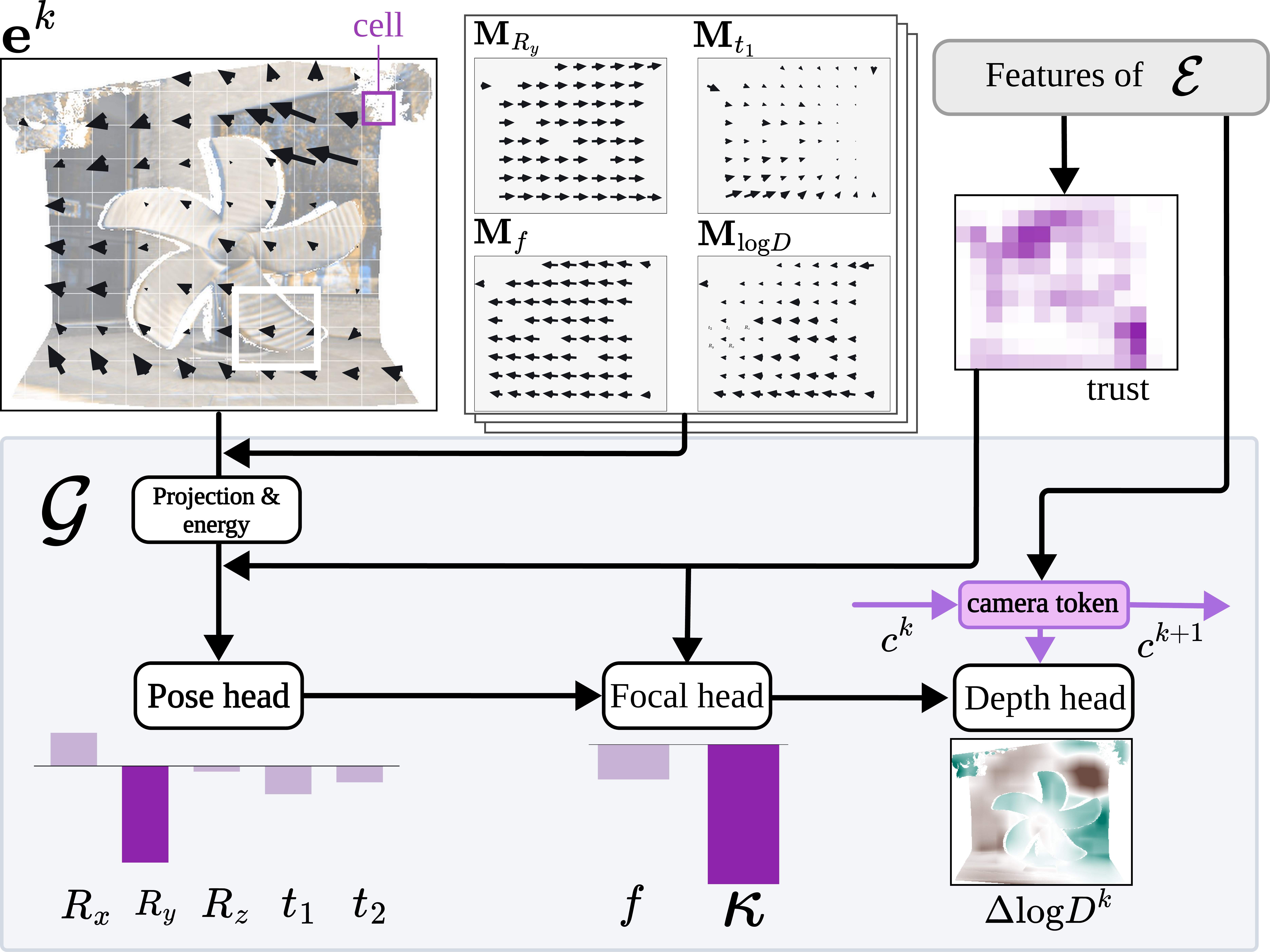}
    \caption{Decoder $\mathcal{G}$ at stage $k$.}
    \label{fig:network_decoder}
  \end{subfigure}
  \vspace{0.4em}
  \begin{subfigure}{\linewidth}
    \centering
    \includegraphics[width=\linewidth]{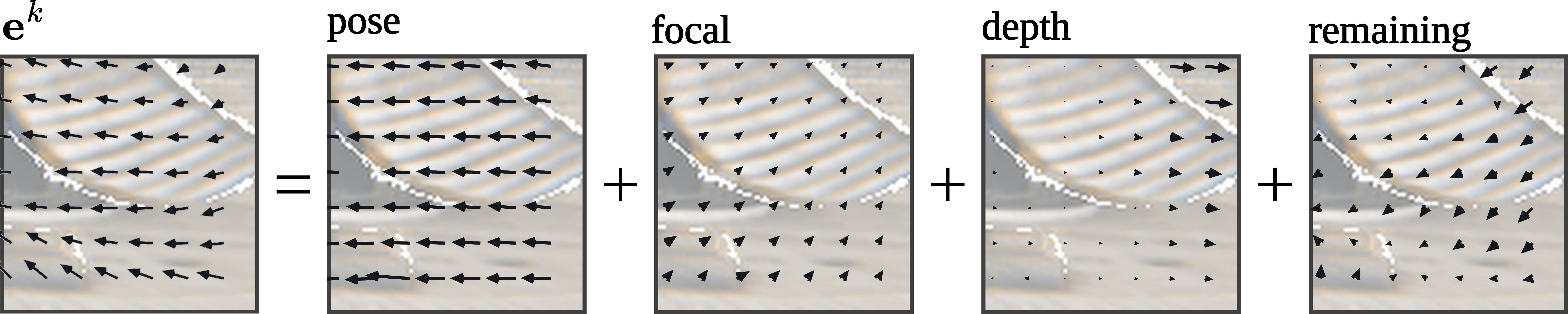}
    \caption{What the step $\Delta\mathbf{q}^k$ explains of $\mathbf{e}^k$.}
    \label{fig:network_split}
  \end{subfigure}
  \caption{\textbf{One stage of SGCF.}
    (a) $\mathcal{G}$ reads $\mathbf{e}^k$ through the movements $\mathbf{M}_j$ of the unknowns (four of seven shown). The pose and focal heads pool the cells with the trust, the depth head reads every cell with global context from a camera token carried across stages, and each head reads what the earlier heads leave.
    (b) Within the white box, $\mathbf{e}^k$ splits into what each step explains and what remains.}
  \label{fig:network}
\end{figure}

To convert this answer into camera and depth steps, SGCF parameterizes the step by the unknowns $\mathbf q=[R_x,R_y,R_z,t_1,t_2,f,\kappa,\log D]$.
$R_x,R_y,R_z$ rotate about the camera axes, $t_1,t_2$ are tangent components of the translation direction, whose length stays at the prior, and $f$ and $\kappa$ are a common focal scale and a focal ratio between the cameras. Log depth $\log D$ is parameterized per cell of a coarse grid by an offset of the prior's log depth and a gain of its finer detail, which keeps single-pixel noise out of the depth (\cref{sec:supp_basis}). Every unknown is measured in the canvas pixels it moves, so all are compared on one scale. As the lookups are explicit functions of $\mathbf q$, we compute the Jacobian analytically (\cref{sec:supp_basis})
\begin{equation}\label{eq:motion_basis}
  \mathbf M^k=\Big(\frac{\partial\mathbf u^B}{\partial\mathbf x}\Big)^{-1}\frac{\partial\mathbf u^B}{\partial\mathbf q}-\Big(\frac{\partial\mathbf u^A}{\partial\mathbf x}\Big)^{-1}\frac{\partial\mathbf u^A}{\partial\mathbf q}
\end{equation}
at $\theta^k$, whose column $\mathbf M_j$ is how a unit change of unknown $j$ moves the two photographs against each other on the canvas. The decoder $\mathcal G$ (Fig.~\ref{fig:network}) predicts the step $\Delta\mathbf q^k$ by comparing $\mathbf e^k$ with these movements. In every cell, it reads the projection of $\mathbf e^k$ onto each $\mathbf M_j$, the energy of $\mathbf M_j$, which tells how observable unknown $j$ is there, and a trust learned from the features of $\mathcal E$. From this evidence, $\mathcal G$ first corrects the cameras and then the depth. As the cameras are shared by the whole canvas, the pose head pools the evidence over all cells, weighted by the trust so that unreliable cells count less, and the focal head does the same after the pose step. The depth head reads every cell on its own, with global context from a camera token that attends over all cells. Each head thus sees only what the earlier steps leave of the answer, which keeps camera errors from being absorbed as scene distortions. The resulting step updates $\theta^k$ to $\theta^{k+1}$, on which the next stage re-renders and measures what remains.

\noindent\textbf{Residual 2D correction.}
The cascade explains most of the misalignment, but not what its parameterization cannot express. An Offset Head on the canvas rebuilt from the corrected cameras predicts a per-pixel offset $\mathbf o$, shared between the photographs as a depth change is, so that regions seen by one camera ($w\in\{0,1\}$) keep their homography:
\begin{equation}\label{eq:offset}
  \mathbf u^A=\mathbf u^A_{\theta^5}(\mathbf x-w\,\mathbf o),\qquad
  \mathbf u^B=\mathbf u^B_{\theta^5}\big(\mathbf x+(1-w)\,\mathbf o\big).
\end{equation}

\noindent\textbf{Objective.}
One error judges each part where its output is produced (dashed in Fig.~\ref{fig:pipeline}; all terms in \cref{sec:supp_objective}). Over the overlap $\Omega$,
\begin{equation}\label{eq:limg}
  \mathcal{L}_{\mathrm{img}}(\mathbf{u}^A,\mathbf{u}^B)=\frac{1}{2|\Omega|}\sum_{\mathbf{x}\in\Omega}\big(1-\rho(\mathbf{x})\big),
\end{equation}
with $\rho$ the zero-normalized cross-correlation of $I^A(\mathbf{u}^A)$ and $I^B(\mathbf{u}^B)$ in $7\times7$ windows, robust to brightness and contrast changes; lookups leaving their photographs are penalized. Applied to the answer $\mathbf e^k$ of Eq.~\eqref{eq:answer}, the updated geometry $\theta^{k+1}$ and the offset of Eq.~\eqref{eq:offset}, with $\operatorname{sg}$ the stop-gradient:
\begin{align}
  \mathcal L^k_{\mathrm{ans}}&=\mathcal L_{\mathrm{img}}\big(\operatorname{sg}[\mathbf u^A_{\theta^k}](\mathbf x),\,\operatorname{sg}[\mathbf u^B_{\theta^k}](\mathbf x+\mathbf e^k)\big),\label{eq:lans}\\
  \mathcal L^k_{\mathrm{geo}}&=\mathcal L_{\mathrm{img}}\big(\mathbf u^A_{\theta^{k+1}},\,\mathbf u^B_{\theta^{k+1}}\big),\label{eq:lgeo}\\
  \mathcal L_{\mathrm{pic}}&=\mathcal L_{\mathrm{img}}\big(\mathbf u^A,\,\mathbf u^B\big)\ \text{of Eq.~\eqref{eq:offset}},\label{eq:lpic}\\
  \mathcal{L}&=\textstyle\sum_{k=0}^{4}\big(\mathcal{L}^k_{\mathrm{ans}}+\mathcal{L}^k_{\mathrm{geo}}\big)+\mathcal{L}_{\mathrm{pic}}+\mathcal{R}.\label{eq:objective}
\end{align}
$\mathcal L^k_{\mathrm{ans}}$ freezes the geometry and trains $\mathcal E$ to measure; $\mathcal G$ reads $\mathbf e^k$ as data, so $\mathcal L^k_{\mathrm{geo}}$ trains $\mathcal G$ to convert it into geometry; $\mathcal L_{\mathrm{pic}}$ trains the Offset Head and refines the final geometry. $\mathcal R$ holds the Offset Head's coarser answer terms and regularizers. Sharing one error, all agree on what ``aligned'' means, and none is trained toward another's output.

\subsection{From Images to Videos}
\label{sec:video}
Estimated frame by frame, the directions a single frame observes poorly, notably of the relative rotation, are filled with its own noise, and outside the overlap, where the picture is a homography of this rotation (Sec.~\ref{sec:mpsc}), the noise shakes the picture directly. We therefore run the same network on chains of three-frame windows that share one frame, with Temporal Coupling Blocks (\cref{sec:supp_tcb}) after each encoder level of $\mathcal E$ and the Offset Head, on the per-cell features $\mathcal G$ reads, and on the pose step. Each block attends to what the neighboring frames hold at the same point, as differences to the current frame, and adds a gated correction. The same point is the same scene point for the features, tracked by RoMa's flow, and the same camera pair for the pose step, with the neighbors' steps expressed in the current frame. A single frame has no neighbors and receives no correction: an image pair is a window of one frame, and one model serves both. For videos, each output is also compared with the neighbors' photographs at the same scene points, and two terms are added: the consistency of consecutive outputs at the same scene points, and the stability against the shake that the estimated cameras add, both defined in \cref{sec:supp_objective}.

%% file: sec/4_experiments.tex
\section{Experiments}
\label{sec:experiments}

\paragraph{Implementation Details} GeoStitch takes its geometric priors from DA3-Giant~\cite{lin2026depthanything3} and its correspondences from RoMa~v2~\cite{edstedt2025romav2}, with both models kept frozen, and has 4.0M trainable parameters.
We first train on the 10,440 image pairs of UDIS-D~\cite{nie2021udis} for 50k iterations, then fine-tune for 20k iterations on these pairs together with 105 training video pairs from StabStitch-D~\cite{nie2024stabstitch}, sampling video clips and image pairs at a ratio of 1:2.
Both stages use AdamW optimizer on four NVIDIA RTX 3090 GPUs with a global batch size of 4, weight decay $10^{-5}$, and a constant learning rate of $10^{-4}$ after a 100-iteration linear warm-up.
For videos, we run DA3 jointly on both streams using 50-frame windows per stream with a 20-frame overlap, and interpolate the camera and depth priors from consecutive windows over their shared frames. Further implementation details are in \cref{sec:supp_impl}.

\begin{table}[t]
\centering
\small
\setlength{\tabcolsep}{0.9pt}
\caption{\textbf{Image stitching on UDIS-D, Classical-147, and IVSD.} The latter two are zero-shot for GeoStitch; $^\dagger$: trained on images only. Best in \textbf{bold}, second-best \underline{underlined}.}
\label{tab:images}
\begin{tabular}{@{}l cc cc cc@{}}
\toprule
& \multicolumn{2}{c}{UDIS-D~\cite{nie2021udis}} & \multicolumn{2}{c}{Classic147~\cite{nie2026ropstitch}} & \multicolumn{2}{c}{IVSD~\cite{jiang2024multispectral}} \\
\cmidrule(lr){2-3}\cmidrule(lr){4-5}\cmidrule(lr){6-7}
Method & PSNR$\uparrow$ & SSIM$\uparrow$ & PSNR$\uparrow$ & SSIM$\uparrow$ & PSNR$\uparrow$ & SSIM$\uparrow$ \\
\midrule
\multicolumn{7}{l}{\textit{Optimization-based}} \\
SIFT+RANSAC & 22.48 & 0.730 & 19.20 & 0.627 & 29.24 & 0.875 \\
APAP~\cite{zaragoza2013apap} & 22.39 & 0.726 & 18.92 & 0.628 & 22.90 & 0.681 \\
SPW~\cite{liao2020spw} & 20.52 & 0.634 & 18.75 & 0.610 & 18.87 & 0.575 \\
LPC~\cite{jia2021lpc} & 20.82 & 0.640 & 18.11 & 0.573 & 21.00 & 0.641 \\
MViS~\cite{ifergane2026mvis} & 23.28 & 0.737 & 19.47 & 0.610 & 29.21 & 0.864 \\
\midrule
\multicolumn{7}{l}{\textit{Learning-based}} \\
UDIS++~\cite{nie2023udis2} & 23.44 & 0.759 & 17.62 & 0.492 & 23.22 & 0.702 \\
D.H.Stitch~\cite{mei2025dunhuang} & 23.93 & 0.773 & 19.64 & 0.622 & 26.62 & 0.815 \\
RopStitch~\cite{nie2026ropstitch} & 24.70 & 0.800 & 17.60 & 0.550 & 26.66 & 0.817 \\
DSFN~\cite{jiang2025dsfn} & 23.44 & 0.757 & 17.42 & 0.484 & 23.89 & 0.723 \\
UniStitch~\cite{mei2026unistitch} & 25.07 & 0.813 & 18.85 & 0.597 & 27.21 & 0.837 \\
PixelStitch~\cite{jin2025pixelstitch} & 25.90 & 0.873 & 20.02 & 0.778 & 28.44 & 0.912 \\
\midrule
\rowcolor[gray]{0.92}
GeoStitch$^\dagger$ (Ours) & \underline{29.48} & \underline{0.940} & \underline{23.85} & \underline{0.891} & \underline{35.58} & \underline{0.965} \\
\rowcolor[gray]{0.92}
GeoStitch (Ours) & \textbf{29.63} & \textbf{0.943} & \textbf{24.34} & \textbf{0.906} & \textbf{35.83} & \textbf{0.969} \\
\bottomrule
\end{tabular}
\end{table}

\begin{figure*}[t]
  \centering
  \includegraphics[width=0.95\textwidth]{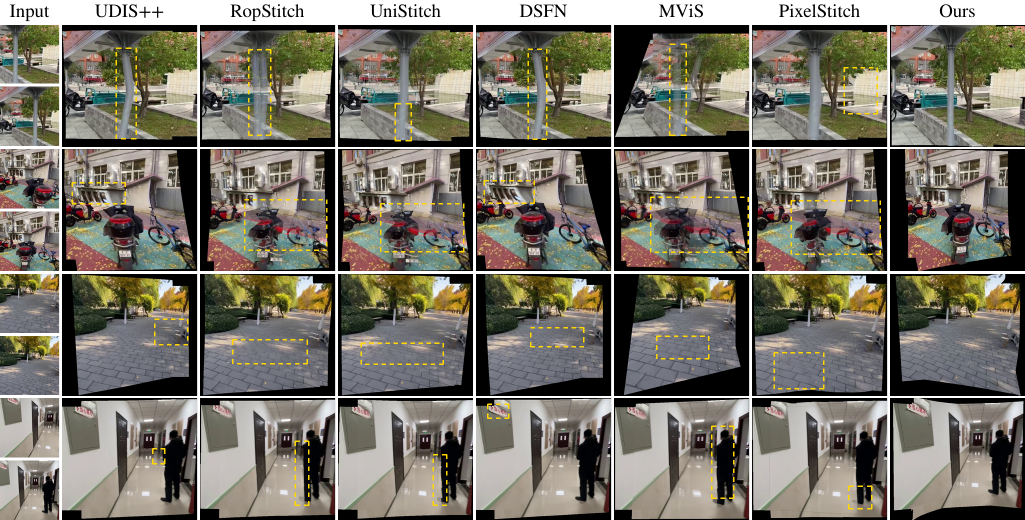}
  \caption{\textbf{Qualitative comparison on UDIS-D.} The dashed boxes indicate artifacts or distortions. More examples are in Fig.~\ref{fig:supp_udisd}}
  \label{fig:udisd_qualitative}
\end{figure*}

\begin{figure*}[t]
  \centering
  \includegraphics[width=0.95\textwidth]{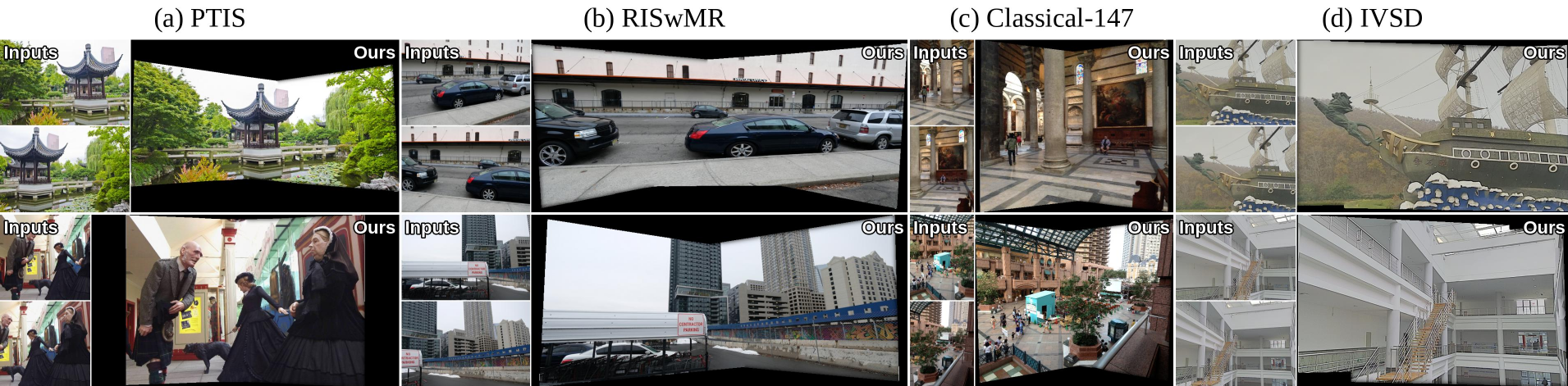}
  \caption{\textbf{Qualitative results on four unseen datasets.} More examples are in Figs.~\ref{fig:supp_classical}--\ref{fig:supp_riswmr}.}
  \label{fig:zeroshot_qualitative}
\end{figure*}

\begin{table*}[t]
    \centering
    \small
    \setlength{\tabcolsep}{3.6pt}
    \caption{\textbf{Video stitching on StabStitch-D.} Stab.\ is the trajectory-based stability score~\cite{nie2018dynamic}; `--' marks a failure in that category.}
    \label{tab:stabd}
    \begin{tabular}{l ccc ccc ccc ccc}
    \toprule
    & \multicolumn{3}{c}{Regular} & \multicolumn{3}{c}{Low-Light} & \multicolumn{3}{c}{Low-Texture} & \multicolumn{3}{c}{Fast-Moving} \\
    \cmidrule(lr){2-4}\cmidrule(lr){5-7}\cmidrule(lr){8-10}\cmidrule(lr){11-13}
    Method & PSNR$\uparrow$ & SSIM$\uparrow$ & Stab.$\uparrow$ & PSNR$\uparrow$ & SSIM$\uparrow$ & Stab.$\uparrow$ & PSNR$\uparrow$ & SSIM$\uparrow$ & Stab.$\uparrow$ & PSNR$\uparrow$ & SSIM$\uparrow$ & Stab.$\uparrow$ \\
    \midrule
    LPC~\cite{jia2021lpc} & 24.22 & 0.812 & 0.481 & -- & -- & -- & -- & -- & -- & 23.88 & 0.813 & 0.501 \\
    UDIS++~\cite{nie2023udis2} & 23.19 & 0.785 & 0.741 & 31.09 & 0.936 & 0.518 & 29.98 & 0.906 & 0.544 & 21.56 & 0.756 & 0.776 \\
    StabStitch~\cite{nie2024stabstitch} & 24.64 & 0.832 & \underline{0.966} & 34.51 & 0.958 & \textbf{0.948} & 33.63 & 0.927 & \textbf{0.932} & 23.36 & 0.787 & \textbf{0.966} \\
    StabStitch++~\cite{nie2025stabstitchpp} & \underline{25.55} & 0.838 & \underline{0.966} & 35.25 & \underline{0.959} & 0.915 & \underline{34.31} & 0.929 & \underline{0.930} & \underline{25.65} & 0.829 & 0.952 \\
    MViS~\cite{ifergane2026mvis} & 25.48 & \underline{0.846} & \textbf{0.968} & \underline{36.18} & \underline{0.959} & 0.930 & 31.06 & \underline{0.935} & 0.906 & 25.40 & \underline{0.848} & 0.961 \\
    \midrule
    \rowcolor[gray]{0.92}
    GeoStitch (Ours) & \textbf{30.56} & \textbf{0.956} & 0.965 & \textbf{39.13} & \textbf{0.980} & \underline{0.933} & \textbf{38.00} & \textbf{0.976} & 0.885 & \textbf{30.03} & \textbf{0.943} & \underline{0.962} \\
    \bottomrule
    \end{tabular}
 \end{table*}

\begin{figure*}[t]
  \centering
  \includegraphics[width=0.95\textwidth]{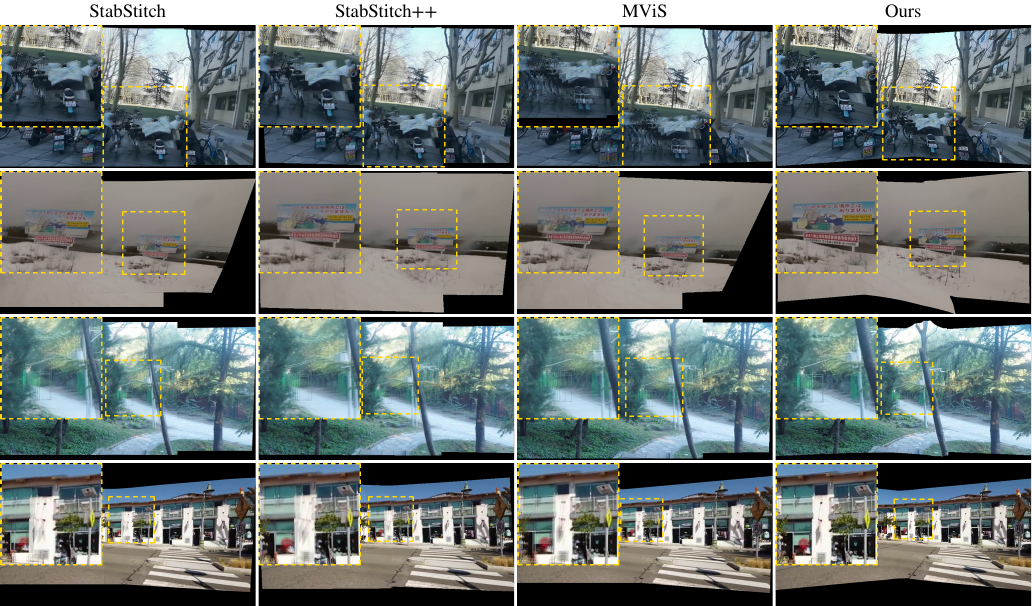}
  \caption{\textbf{Qualitative comparison on StabStitch-D.} The enlarged regions show ghosting and blur in the overlap of the baselines. More examples are in Figs.~\ref{fig:supp_stabd_ab}}
  \label{fig:stabd_qualitative}
\end{figure*}

\subsection{Image Stitching}
\label{sec:exp_images}
We evaluate image stitching on the UDIS-D test split and zero-shot on the 147-pair classical dataset~\cite{nie2026ropstitch}, the real visible-light images of IVSD~\cite{jiang2024multispectral}, PTIS~\cite{zhang2014parallax}, and RISwMR~\cite{herrmann2018robust}.
Following~\cite{nie2026ropstitch,mei2026unistitch}, PSNR and SSIM are computed on the overlap region of each method's output.

In Tab.~\ref{tab:images}, both GeoStitch and its image-only variant GeoStitch$^\dagger$ outperform all baselines on the three datasets. Against PixelStitch, the strongest baseline on UDIS-D, GeoStitch raises PSNR from 25.90 to 29.63\,dB and SSIM from 0.873 to 0.943. In Fig.~\ref{fig:udisd_qualitative}, the baselines bend the pillar, duplicate the scooter, misalign the paving joints, and fragment the person, while GeoStitch keeps all of them intact.
These results highlight the value of correcting the cameras and the shared scene depth in 3D rather than relying solely on 2D deformation.

The advantage of GeoStitch is even more pronounced in the zero-shot setting, where its margin over the strongest baselines grows from 3.73\,dB on UDIS-D to 4.32\,dB on the classical dataset and 6.59\,dB on IVSD. Fig.~\ref{fig:zeroshot_qualitative} further shows that GeoStitch excels on challenging out-of-domain scenes, preserving the structure of people and cars close to the cameras and of indoor scenes with large depth ranges.
This validates the superior generalization of GeoStitch.

\subsection{Video Stitching}
\label{sec:exp_videos}
\begin{table*}[t]
    \centering
    \small
    \setlength{\tabcolsep}{4.5pt}
    \caption{\textbf{Multi-camera video stitching on MMCD.} GV is the geometric variance of corresponding keypoints across views. Zero-shot methods are neither trained nor optimized on the test scenes. TR: temporal regularization; PS: post-hoc smoothing. }
    \label{tab:mmcd}
    \begin{tabular}{l c ccc ccc ccc ccc}
    \toprule
    & & \multicolumn{3}{c}{$N=3$} & \multicolumn{3}{c}{$N=4$} & \multicolumn{3}{c}{$N=5$} & \multicolumn{3}{c}{$N=6$} \\
    \cmidrule(lr){3-5}\cmidrule(lr){6-8}\cmidrule(lr){9-11}\cmidrule(lr){12-14}
    Method & Zero-shot & GV$\downarrow$ & Stab.$\uparrow$ & Succ. & GV$\downarrow$ & Stab.$\uparrow$ & Succ. & GV$\downarrow$ & Stab.$\uparrow$ & Succ. & GV$\downarrow$ & Stab.$\uparrow$ & Succ. \\
    \midrule
    \multicolumn{14}{l}{\textit{Multi-image stitching}} \\
    APAP~\cite{zaragoza2013apap} & \ding{55} & 2.9 & .850 & 19/22 & 5.0 & .837 & 9/10 & 2.4 & .846 & \textbf{11/11} & 4.0 & .875 & 8/10 \\
    GSP~\cite{chen2016gsp} & \ding{55} & \underline{2.8} & .648 & 19/22 & \underline{2.5} & .649 & 9/10 & \textbf{2.1} & .625 & \textbf{11/11} & 3.0 & .672 & 9/10 \\
    SPW~\cite{liao2020spw} & \ding{55} & 4.8 & .807 & \textbf{22/22} & 10.4 & .716 & \textbf{10/10} & 2.5 & .835 & 10/11 & 14.8 & .745 & \textbf{10/10} \\
    GSP + TR & \ding{55} & 3.1 & .863 & 19/22 & 2.8 & \underline{.898} & 9/10 & 3.2 & .817 & \textbf{11/11} & 3.5 & .879 & 9/10 \\
    GSP + PS & \ding{55} & \textbf{2.7} & .816 & 19/22 & \textbf{2.4} & .841 & 9/10 & \textbf{2.1} & .783 & \textbf{11/11} & \textbf{2.8} & .867 & 9/10 \\
    \midrule
    \multicolumn{14}{l}{\textit{Video stitching}} \\
    StabStitch++~\cite{nie2025stabstitchpp} & \checkmark & 27.8 & .799 & \textbf{22/22} & N/A & N/A & N/A & N/A & N/A & N/A & N/A & N/A & N/A \\
    MViS~\cite{ifergane2026mvis} & \ding{55} & 3.1 & \textbf{.917} & \textbf{22/22} & 2.8 & \textbf{.925} & \textbf{10/10} & \underline{2.3} & \textbf{.874} & \textbf{11/11} & 3.0 & \textbf{.930} & \textbf{10/10} \\
    \midrule
    \rowcolor[gray]{0.92}
    GeoStitch (Ours) & \checkmark & 3.1 & \underline{.903} & \textbf{22/22} & 3.9 & .891 & \textbf{10/10} & 2.4 & \underline{.871} & \textbf{11/11} & \underline{2.9} & \underline{.921} & \textbf{10/10} \\
    \bottomrule
    \end{tabular}
\end{table*}

\begin{figure*}[t]
  \centering
  \includegraphics[width=0.95\textwidth]{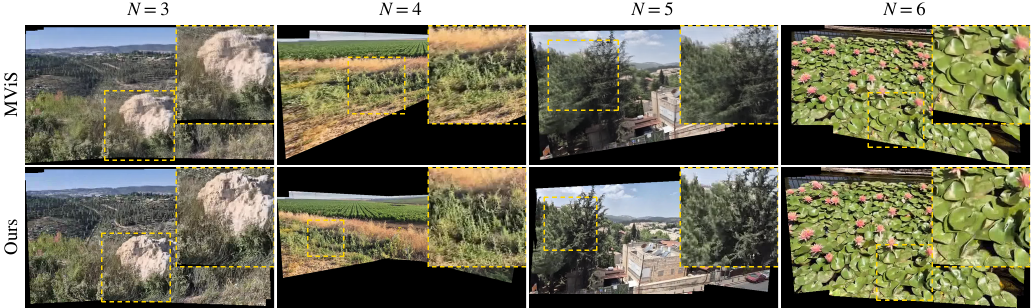}
  \caption{\textbf{Qualitative comparison with MViS on MMCD.} The enlarged regions show the details that MViS blurs in the overlap.}
  \label{fig:mmcd_qualitative}
\end{figure*}

We further evaluate video stitching on the 20 test video pairs of StabStitch-D~\cite{nie2024stabstitch}, reporting PSNR and SSIM together with the trajectory-based stability score (Stab.)~\cite{nie2018dynamic}.
The baselines include framewise image stitchers LPC~\cite{jia2021lpc} and UDIS++~\cite{nie2023udis2}, online warp-smoothing methods StabStitch~\cite{nie2024stabstitch} and StabStitch++~\cite{nie2025stabstitchpp}, and MViS~\cite{ifergane2026mvis}, which performs per-video optimization at test time.

GeoStitch again achieves the highest PSNR and SSIM in all four categories of Tab.~\ref{tab:stabd}, surpassing the strongest baseline by 2.95 to 5.01\,dB in PSNR. By learning temporal consistency in 3D rather than smoothing or optimizing warps over time, it reaches comparable stability, within 0.015 of the most stable method on Regular, Low-Light, and Fast-Moving. On Low-Texture, the video baselines are more stable (up to 0.932 \vs 0.885), likely because these scenes offer too little visual evidence to correct large deviations in the geometric priors. In Fig.~\ref{fig:stabd_qualitative}, the enlarged regions reveal ghosting and blur in the overlap of the baselines, while GeoStitch keeps the content sharp.
Prior video stitching trades spatial quality for stability, whereas GeoStitch attains both in a single feed-forward pass by correcting the geometry of each frame jointly with its neighbors.

\subsection{Zero-shot to Multi-Camera Videos}
\label{sec:exp_multi}
\begin{table}[t]
\centering
\footnotesize
\setlength{\tabcolsep}{3.2pt}
\caption{\textbf{Component ablation of GeoStitch.} $^\dagger$: trained on images only. StabStitch-D results are averaged over all test videos.}
\label{tab:ablation}
\begin{tabular}{l cc ccc}
\toprule
& \multicolumn{2}{c}{UDIS-D} & \multicolumn{3}{c}{StabStitch-D} \\
\cmidrule(lr){2-3}\cmidrule(lr){4-6}
Variant & PSNR$\uparrow$ & SSIM$\uparrow$ & PSNR$\uparrow$ & SSIM$\uparrow$ & Stab.$\uparrow$ \\
\midrule
GeoStitch$^\dagger$  & 29.48 & 0.940 & 32.72 & 0.953 & 0.836 \\
w/o SGCF             & 21.35 & 0.635 & 23.96 & 0.796 & 0.900 \\
w/o Offset Head      & 24.89 & 0.822 & 27.84 & 0.863 & 0.936 \\
\midrule
\rowcolor[gray]{0.92}
GeoStitch (full)     & 29.63 & 0.943 & 34.43 & 0.964 & 0.936 \\
\bottomrule
\end{tabular}
\end{table}

\begin{figure}[t]
  \centering
  \includegraphics[width=0.95\linewidth]{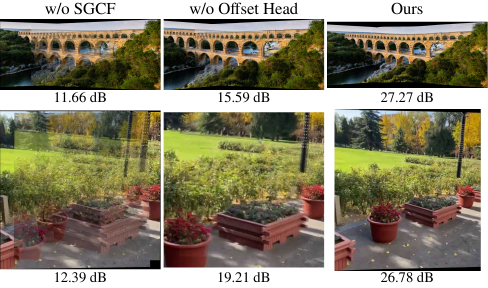}
 \caption{\textbf{Qualitative ablation on UDIS-D.} PSNR is reported below each result.}
  \label{fig:ablation_qualitative}
\end{figure}
Beyond two cameras, GeoStitch also stitches multi-camera videos zero-shot on MMCD~\cite{ifergane2026mvis}, with 53 scenes recorded by three to six handheld cameras. The same two-view model is applied to every overlapping pair, and all cameras are rendered through one shared MPSC (\cref{sec:supp_video}). Following MViS, we report the geometric variance (GV) of corresponding keypoints, Stab., and the number of successfully stitched scenes (Succ.), and compare with its baselines.

Although GeoStitch never explicitly models the relations among more than two cameras, its GV and Stab.\ stay close to those of MViS for every $N$ except $N=4$, even though MViS optimizes each video at test time, and only these two stitch all 53 scenes in Tab.~\ref{tab:mmcd}.
Both metrics, however, are computed on sparse keypoints and do not reflect the quality of the rest of the frame.
In Fig.~\ref{fig:mmcd_qualitative}, MViS fits a single homography per view to feature matches and smooths it for stability, which blurs the content at other depths, while GeoStitch preserves fine details. Correcting each camera pair in 3D and rendering all cameras through a shared MPSC (\cref{sec:supp_video}) thus extend GeoStitch to multiple cameras without retraining.

\subsection{Ablation Studies}
\label{sec:exp_ablation}

Tab.~\ref{tab:ablation} and Fig.~\ref{fig:ablation_qualitative} ablate the components of GeoStitch, where all variants except the image-only GeoStitch$^\dagger$ share the weights of the full model.
Rendered directly from the geometric priors, the stitched frame has heavy ghosting. SGCF removes most of it by correcting the cameras and scene geometry, already reaching the stability of the full model, and the Offset Head recovers the remaining details that the geometry cannot express, leaving stability unchanged. Learning temporal consistency improves both stability (0.936 \vs 0.836) and quality (34.43 \vs 32.72\,dB) over GeoStitch$^\dagger$.

%% file: sec/5_conclusion.tex
\section{Conclusion}
\label{sec:conclusion}

We present GeoStitch, a feed-forward model that casts image and video stitching as 3D scene inference. Starting from the priors of a 3D foundation model, GeoStitch renders both views onto MPSC, which gives every pixel its own center of projection so that the stitched frame shows only what the cameras observed, and provides a common domain for measuring their disagreement.
SGCF then jointly corrects the cameras and canvas depth across frames through a coarse-to-fine cascade, removing the geometric errors that cause ghosting and broken structures. Experiments demonstrate that a single GeoStitch model achieves state-of-the-art performance on both image and video stitching and generalizes zero-shot to unseen datasets and multi-camera videos.
By jointly correcting and rendering shared 3D geometry, GeoStitch combines structural fidelity with temporal stability, establishing 3D scene inference as a practical foundation for stitching.

%% file: sec/X_suppl_arxiv.tex
\clearpage
\maketitlesupplementary
\appendix

\setcounter{section}{0}
\renewcommand{\thesection}{\Alph{section}}

\noindent In this supplementary material, we provide the details of our method, the details of the implementation and evaluation, and additional qualitative results.

\smallskip
\noindent In addition to this document, we include a set of videos under \texttt{videos/}. The structure and content of the videos are described in Appendix~\ref{sec:supp_videos}.

\medskip
\noindent{\large\bfseries Content:}

\begin{figure}[H]
  \centering
  \includegraphics[width=\linewidth,height=\textheight,keepaspectratio]{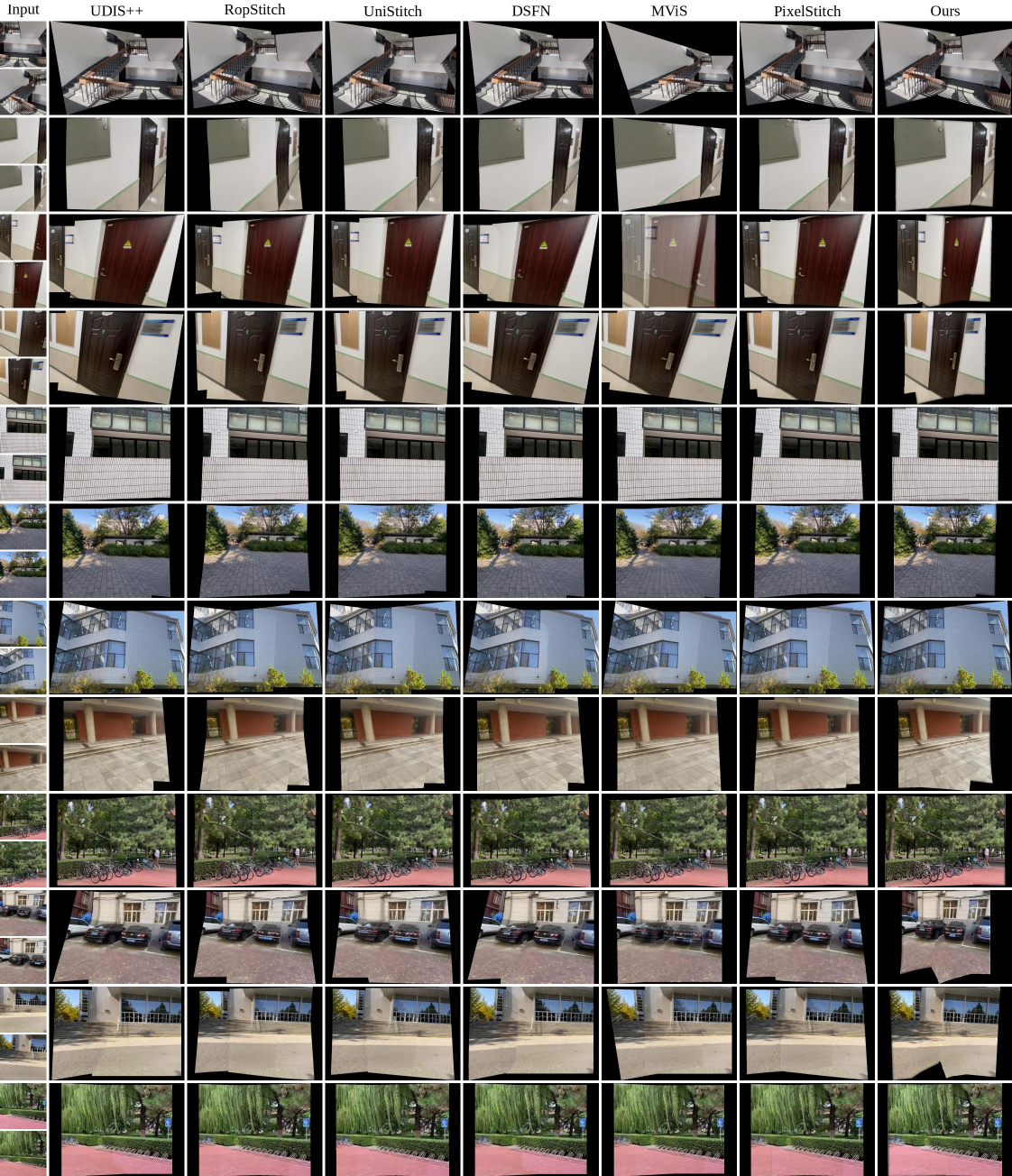}
  \caption{\textbf{Additional qualitative comparison on UDIS-D.}}
  \label{fig:supp_udisd}
\end{figure}

\begin{figure}[H]
  \centering
  \includegraphics[width=\linewidth,height=\textheight,keepaspectratio]{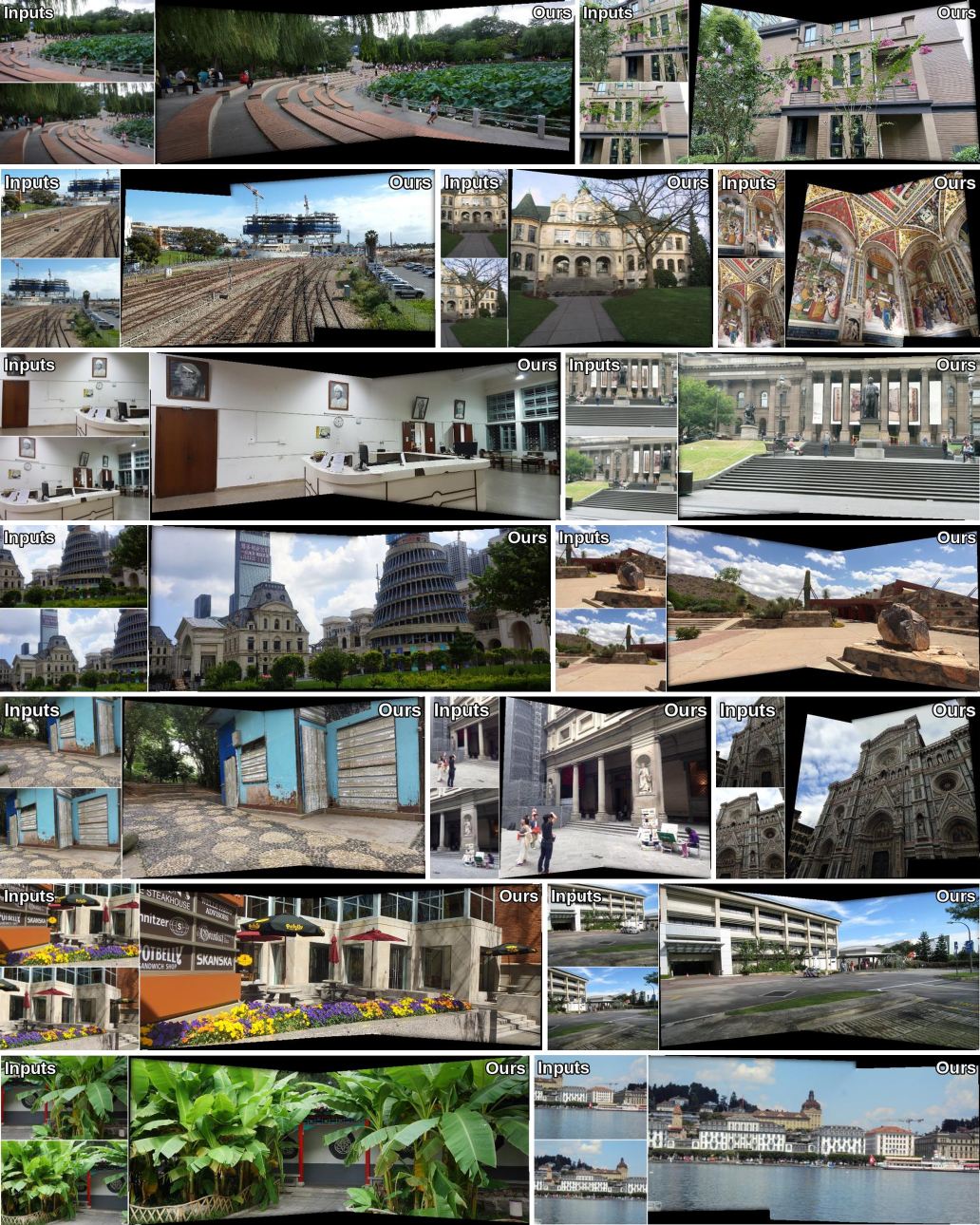}
  \caption{\textbf{Zero-shot qualitative comparison on Classical-147.}}
  \label{fig:supp_classical}
\end{figure}

\begin{figure}[H]
  \centering
  \includegraphics[width=\linewidth,height=\textheight,keepaspectratio]{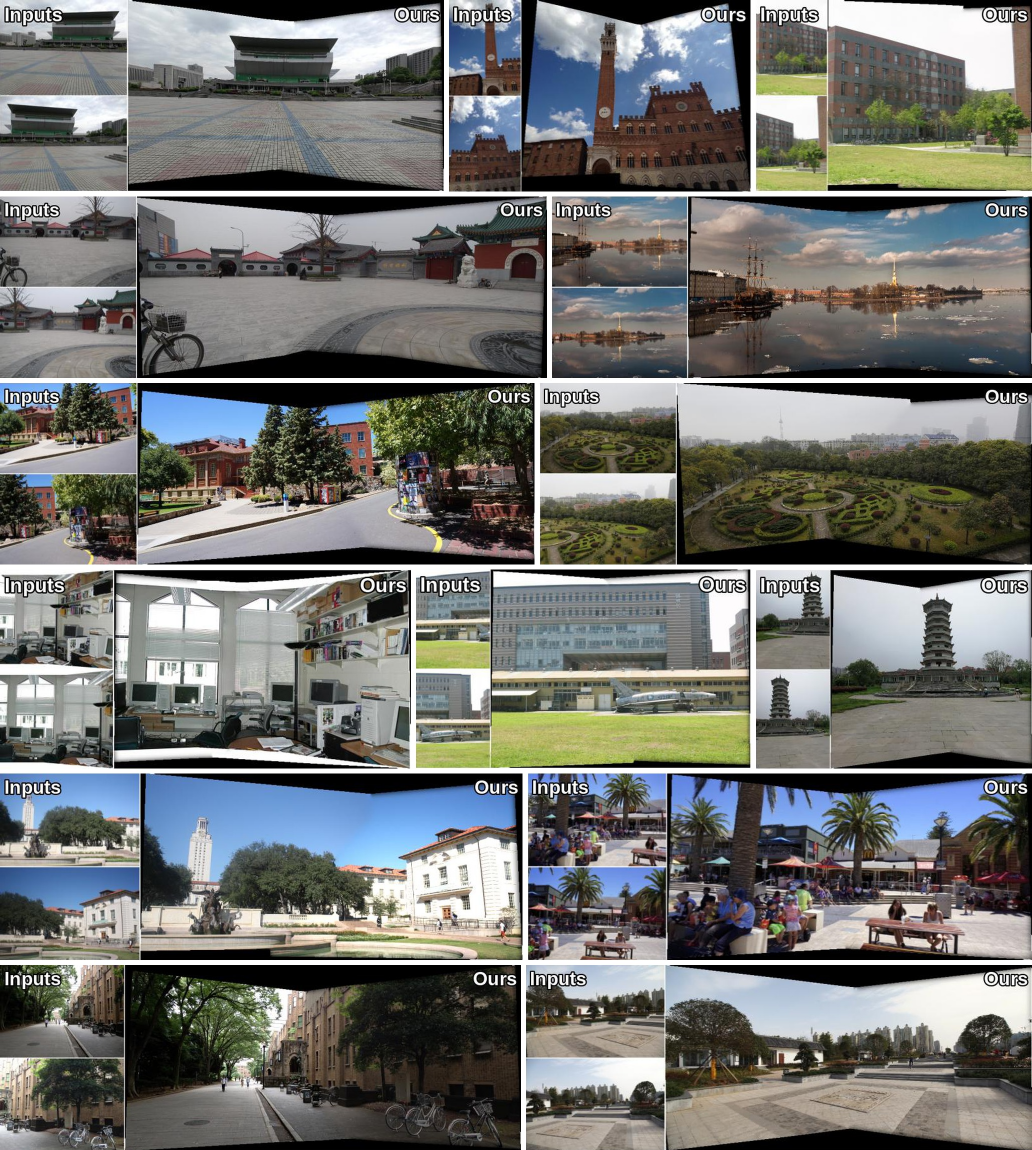}
  \caption{\textbf{Zero-shot qualitative comparison on Classical-147 (continued).}}
  \label{fig:supp_classical_2}
\end{figure}

\begin{figure}[H]
  \centering
  \includegraphics[width=\linewidth,height=\textheight,keepaspectratio]{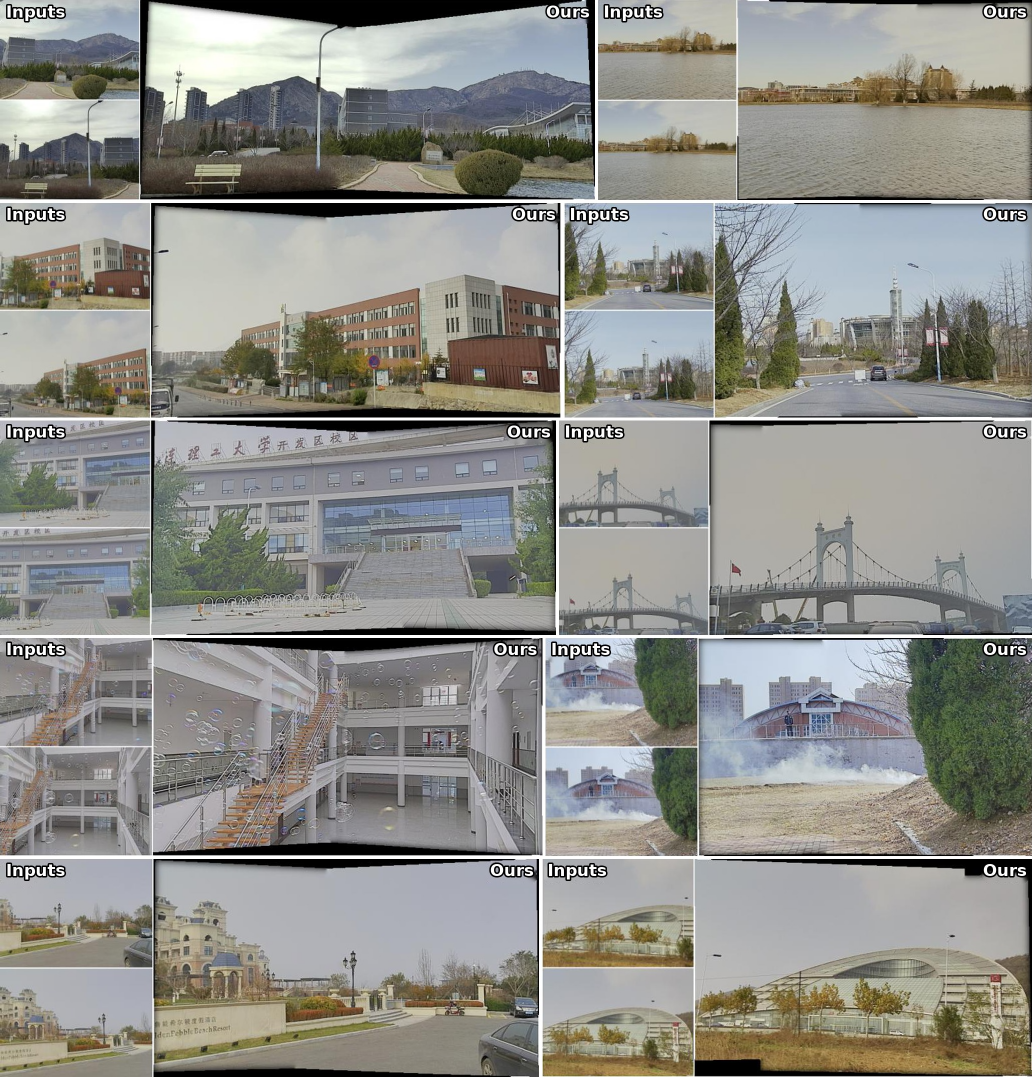}
  \caption{\textbf{Zero-shot qualitative comparison on IVSD.}}
  \label{fig:supp_ivsd}
\end{figure}

\begin{figure}[H]
  \centering
  \includegraphics[width=\linewidth,height=\textheight,keepaspectratio]{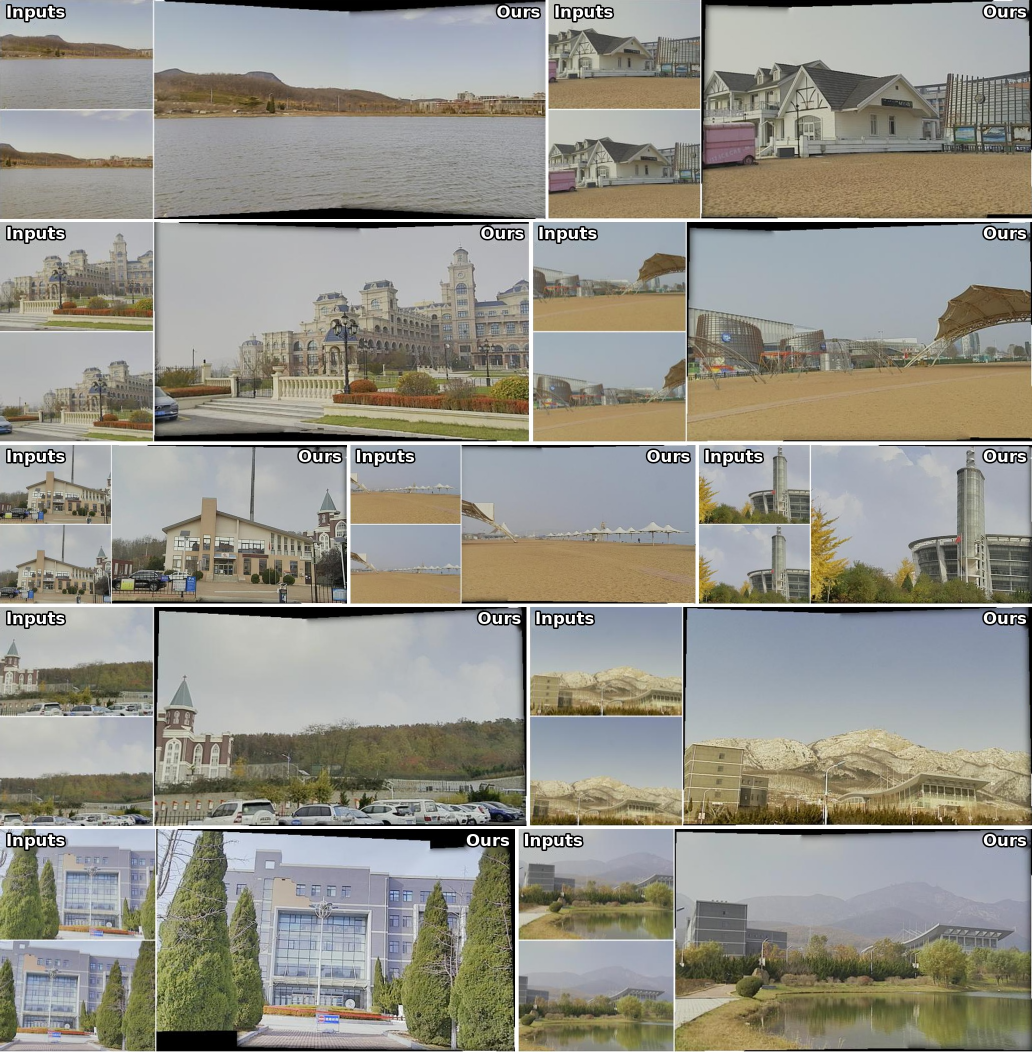}
  \caption{\textbf{Zero-shot qualitative comparison on IVSD (continued).}}
  \label{fig:supp_ivsd_1}
\end{figure}

\begin{figure}[H]
  \centering
  \includegraphics[width=\linewidth,height=\textheight,keepaspectratio]{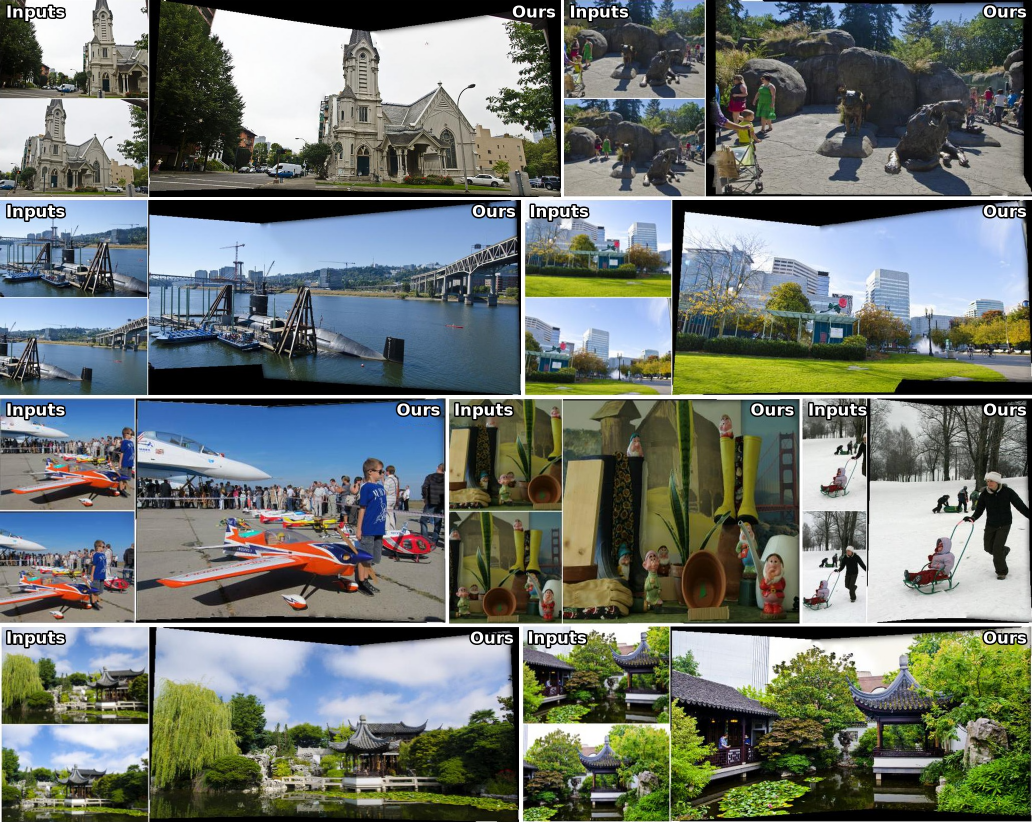}
  \caption{\textbf{Zero-shot qualitative comparison on PTIS.}}
  \label{fig:supp_ptis}
\end{figure}

\begin{figure}[H]
  \centering
  \includegraphics[width=\linewidth,height=\textheight,keepaspectratio]{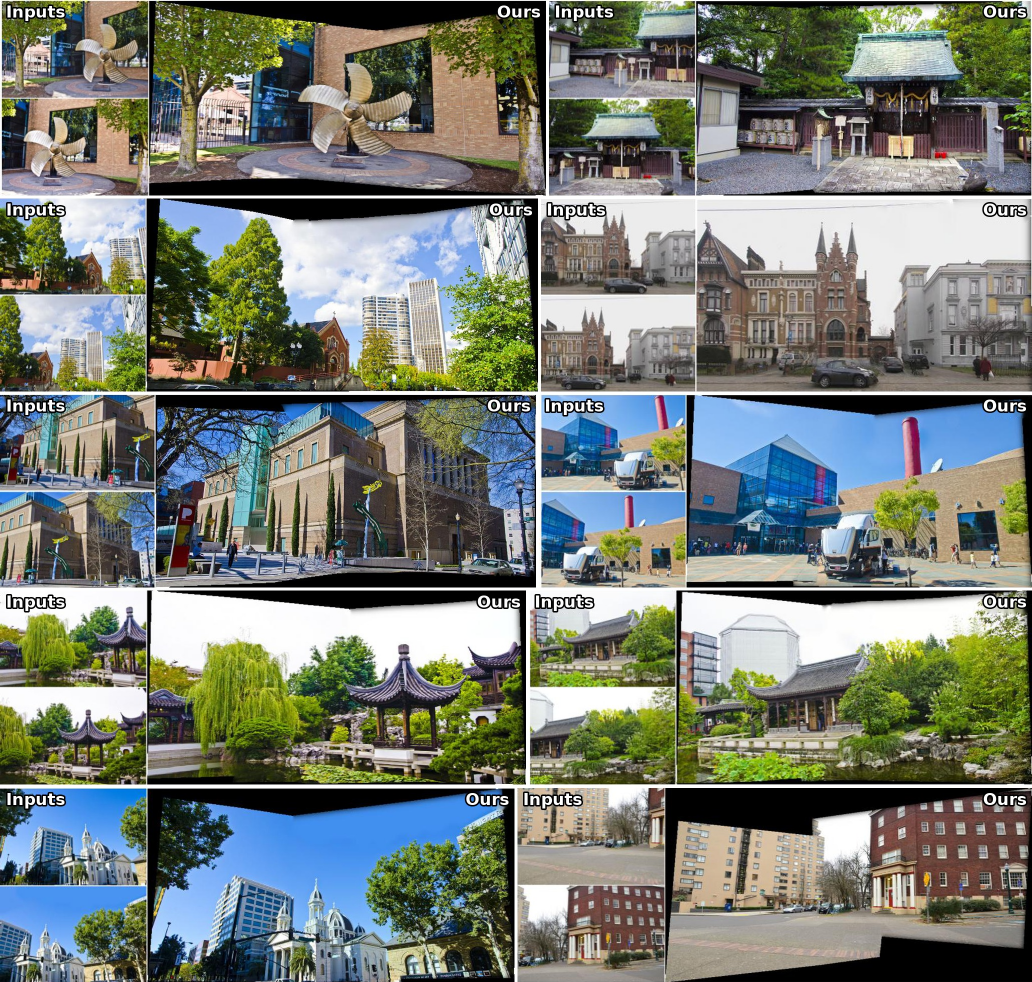}
  \caption{\textbf{Zero-shot qualitative comparison on PTIS (continued).}}
  \label{fig:supp_ptis_2}
\end{figure}

\begin{figure}[H]
  \centering
  \includegraphics[width=\linewidth,height=\textheight,keepaspectratio]{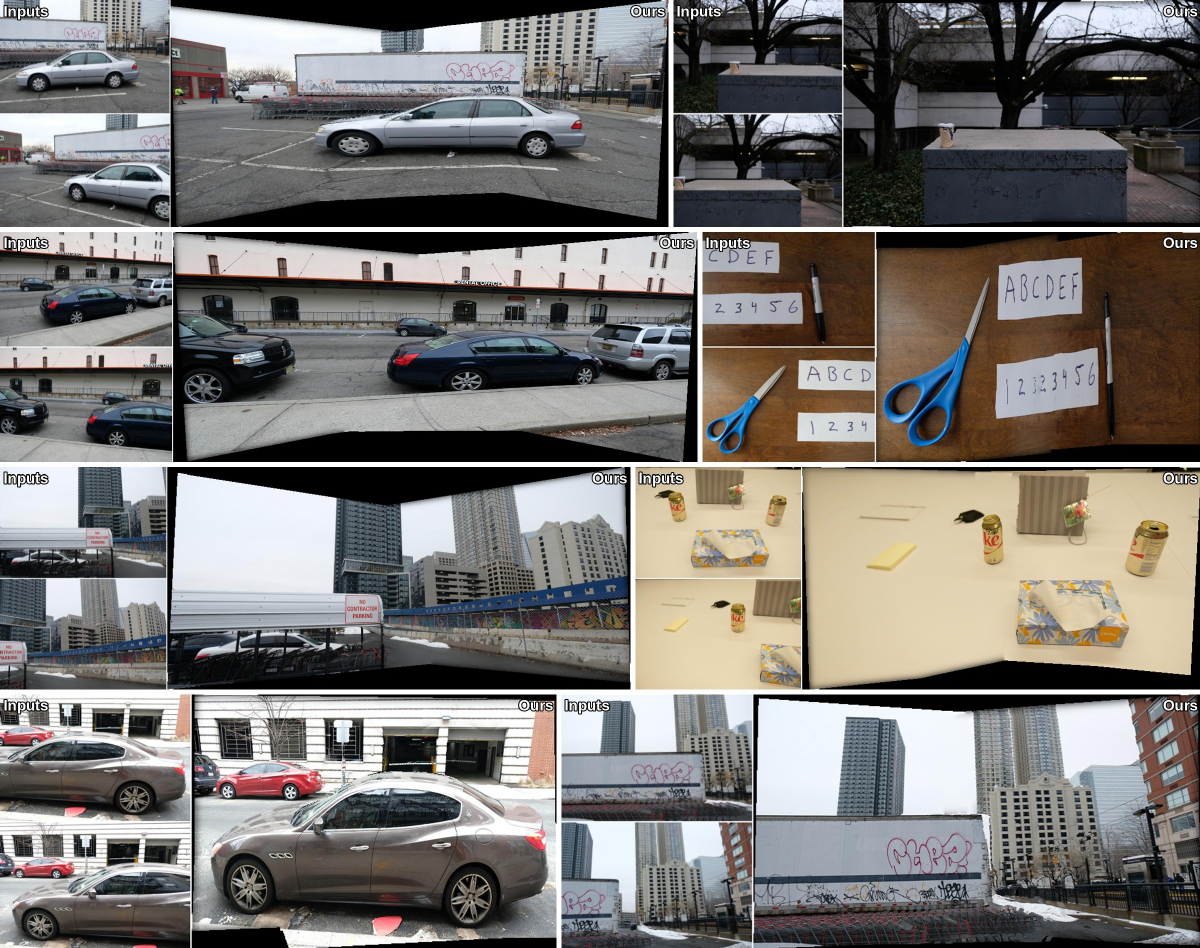}
  \caption{\textbf{Zero-shot qualitative comparison on RISwMR.}}
  \label{fig:supp_riswmr}
\end{figure}

\begin{figure}[H]
  \centering
  \includegraphics[width=\linewidth,height=\textheight,keepaspectratio]{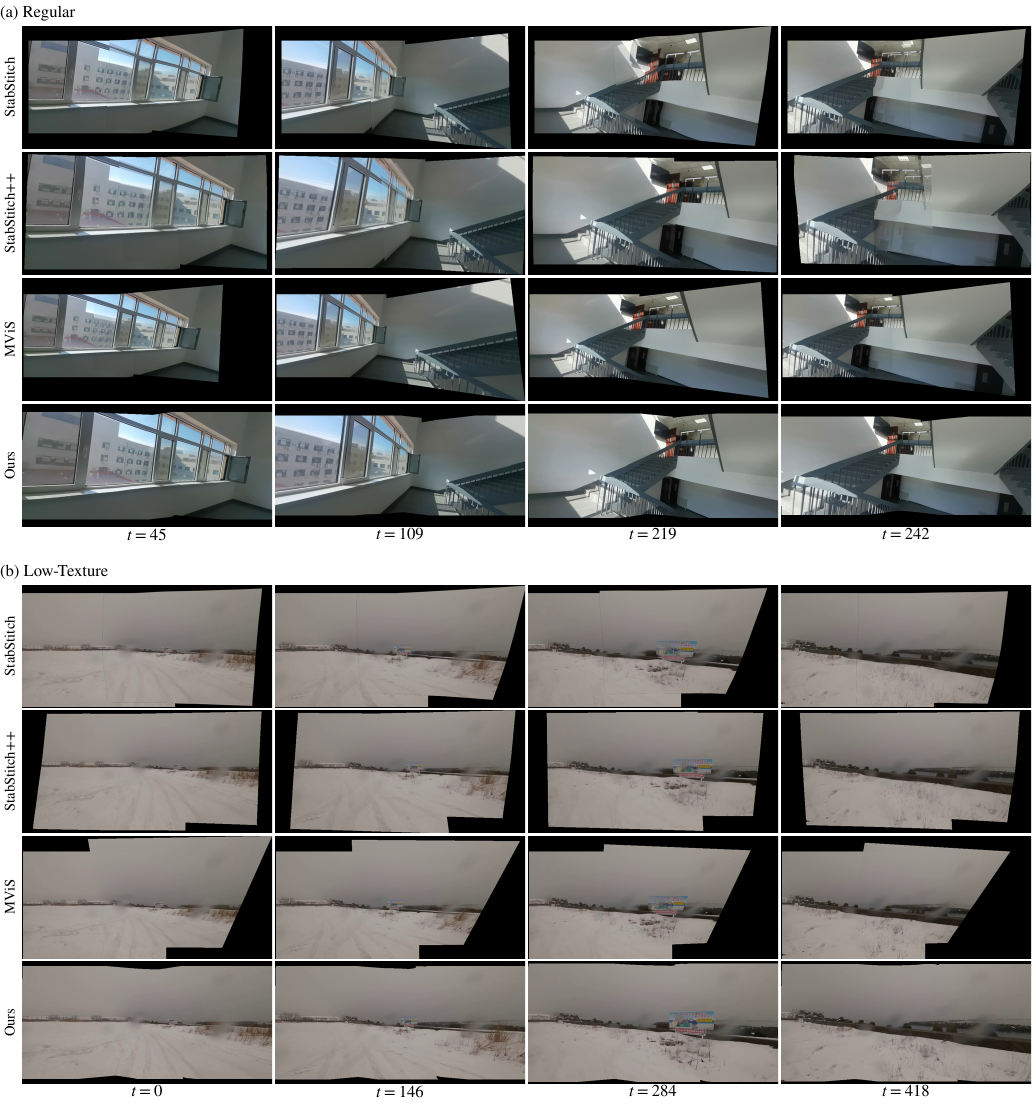}
  \caption{\textbf{Additional qualitative comparison on StabStitch-D.} $t$ is the frame index; the stitched videos are provided under \texttt{videos/}.}
  \label{fig:supp_stabd_ab}
\end{figure}

\begin{figure}[H]
  \centering
  \includegraphics[width=\linewidth,height=\textheight,keepaspectratio]{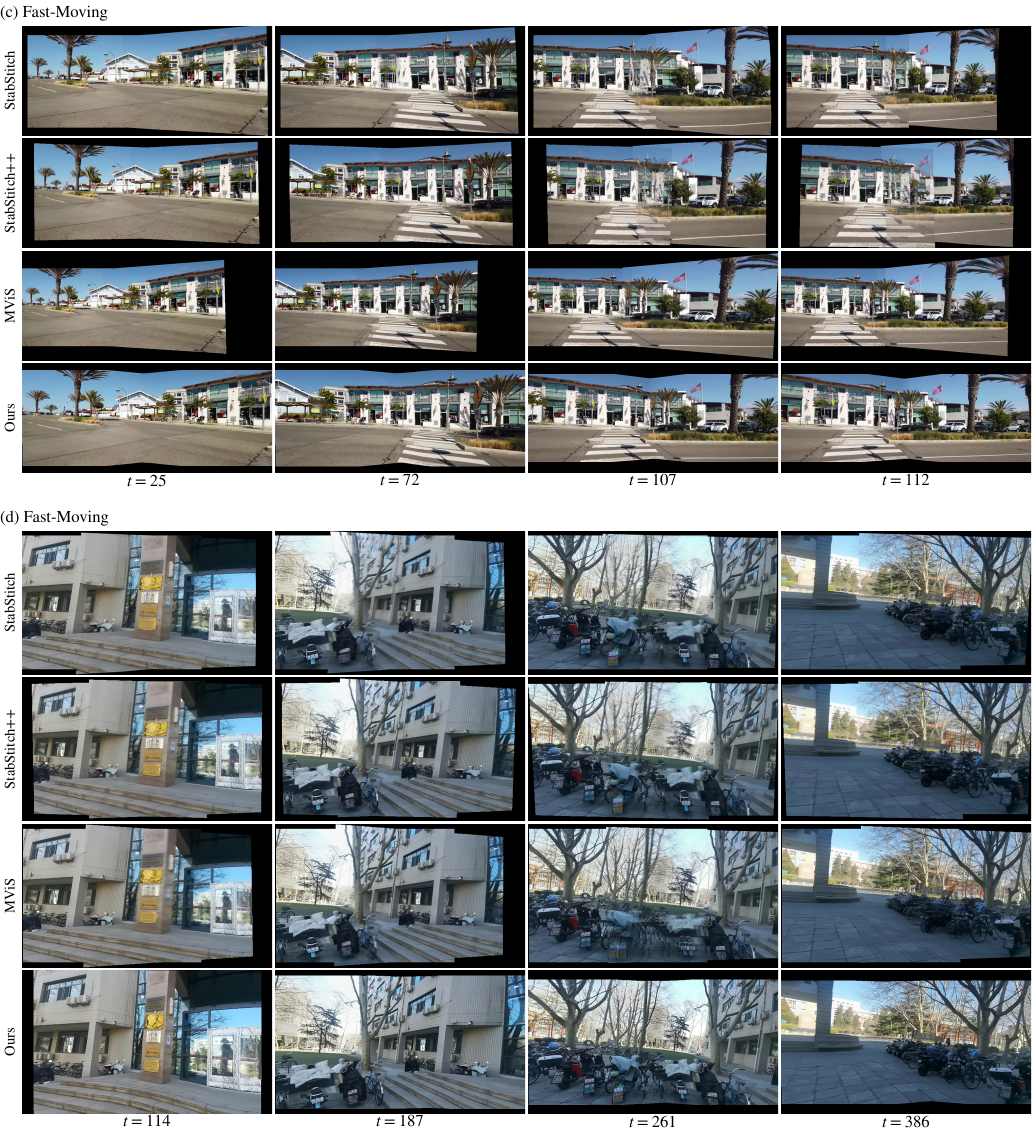}
  \caption{\textbf{Additional qualitative comparison on StabStitch-D (continued).}}
  \label{fig:supp_stabd_cd}
\end{figure}

\begin{figure}[H]
  \centering
  \includegraphics[width=\linewidth,height=\textheight,keepaspectratio]{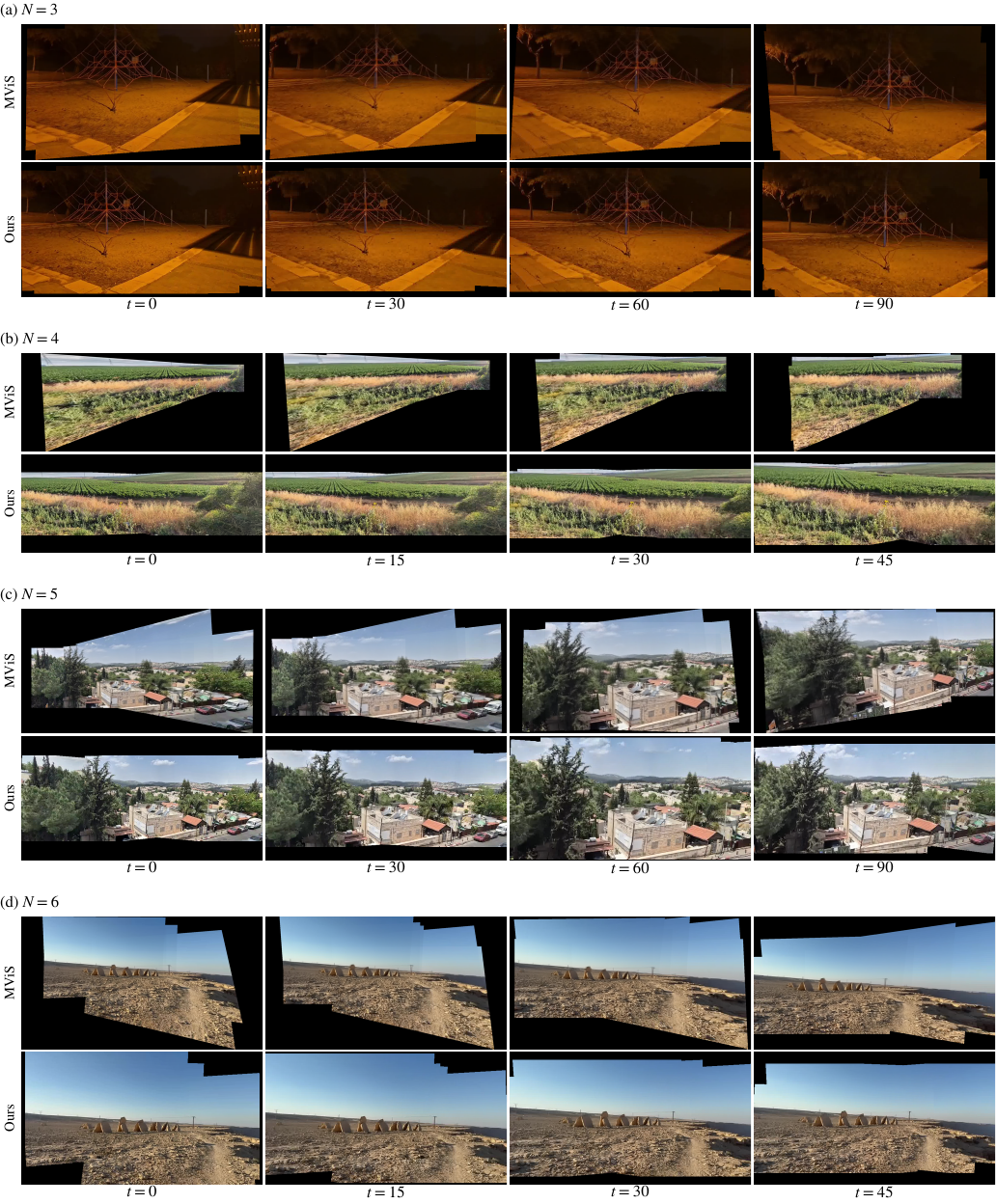}
  \caption{\textbf{Additional qualitative comparison with MViS on MMCD.} $N$ is the number of cameras.}
  \label{fig:supp_mmcd}
\end{figure}

\smallskip
\noindent This document contains the following:
\begin{itemize}[leftmargin=0pt,label={},itemsep=4pt,topsep=4pt,parsep=0pt]
  \item Appendix~\ref{sec:supp_videos}.\ \ An Overview of the Supplementary Videos
  \item Appendix~\ref{sec:supp_method}.\ \ Method Details:
  \begin{itemize}[leftmargin=2.4em,label={},itemsep=2pt,topsep=2pt,parsep=0pt]
    \item \S\,\ref{sec:supp_mpsc}.\ \ Rendering through MPSC
    \item \S\,\ref{sec:supp_projection}.\ \ Projection onto MPSC
    \item \S\,\ref{sec:supp_basis}.\ \ Geometry Parameterization and Jacobian
    \item \S\,\ref{sec:supp_tcb}.\ \ Temporal Coupling Block
    \item \S\,\ref{sec:supp_objective}.\ \ Training Objective
  \end{itemize}
  \item Appendix~\ref{sec:supp_impl}.\ \ Implementation and Evaluation:
  \begin{itemize}[leftmargin=2.4em,label={},itemsep=2pt,topsep=2pt,parsep=0pt]
    \item \S\,\ref{sec:supp_render}.\ \ Rendering
    \item \S\,\ref{sec:supp_training}.\ \ Training
    \item \S\,\ref{sec:supp_video}.\ \ Video Training and Inference
    \item \S\,\ref{sec:supp_metrics}.\ \ Datasets and Metrics
  \end{itemize}
  \item Appendix~\ref{sec:supp_results}.\ \ Additional Qualitative Results:
  \begin{enumerate}[leftmargin=3.6em,label=\arabic*),itemsep=2pt,topsep=2pt,parsep=0pt]
    \item Comparisons on UDIS-D (Fig.~\ref{fig:supp_udisd})
    \item Zero-shot Comparisons on Classical-147, IVSD, PTIS and RISwMR (Figs.~\ref{fig:supp_classical}--\ref{fig:supp_riswmr})
    \item Comparisons on StabStitch-D (Figs.~\ref{fig:supp_stabd_ab},~\ref{fig:supp_stabd_cd})
    \item Comparisons with MViS on MMCD (Fig.~\ref{fig:supp_mmcd})
  \end{enumerate}
\end{itemize}

\section{Supplementary Videos}
\label{sec:supp_videos}
Temporal stability cannot be judged from still frames, so we include nine videos under \texttt{video/}. \texttt{GeoStitch\_method\_overview.mp4} illustrates the method, \ie, how MPSC confines the effect of the depth to the overlap and how GeoStitch corrects the geometry in 3D before rendering. The four \texttt{2views\_video\_stitching\_*.mp4} videos show one test video from each category of StabStitch-D (Regular, Low-Texture, Low-Light and Fast-Moving), with the stitched results of StabStitch, StabStitch++, MViS and GeoStitch played side by side. The four \texttt{multi\_camera\_stitching\_*.mp4} videos show one MMCD scene for each number of cameras, $N=3$ to $6$, with the results of MViS and GeoStitch, which is applied zero-shot. In all videos, shake and misalignment near the overlap are best seen when the videos are played at full resolution.

\section{Method Details}
\label{sec:supp_method}
\subsection{Rendering through MPSC}
\label{sec:supp_mpsc}
We describe MPSC under ideal geometry, in which the pose $(\mathbf R,\mathbf t)$ from camera A to camera B, the intrinsics $\mathbf K^A$ and $\mathbf K^B$, and the 3D points of both views, whose union forms one surface $\mathcal S$, are known, and drop the time index $t$. The canvas is a pixel grid in the coordinates of $\mathbf K^A$, extended beyond the frame of photograph A by 200 pixels on every side. All its rays share the orientation $\mathbf R^{1/2}=\exp(\tfrac12\log\mathbf R)$, halfway between the two cameras, while each pixel $\mathbf x=(x,y)$ has its own center on the baseline from $\mathbf c^A=\mathbf 0$ to $\mathbf c^B=-\mathbf R^\top\mathbf t$, placed by the center weight $w(\mathbf x)\in[0,1]$ of Eq.~\eqref{eq:supp_weight}:
\begin{equation}\label{eq:supp_ray}
  \begin{aligned}
    \mathbf c(\mathbf x)&=w(\mathbf x)\,\mathbf c^B,\\
    \mathbf r(\mathbf x)&=(\mathbf R^{1/2})^\top(\mathbf K^A)^{-1}\tilde{\mathbf x}.
  \end{aligned}
\end{equation}
The pixel shows the first point of $\mathcal S$ along its ray,
\begin{equation}\label{eq:supp_point}
  \mathbf X(\mathbf x)=\mathbf c(\mathbf x)+D(\mathbf x)\,\mathbf r(\mathbf x),
\end{equation}
where $D$ is the depth of this point along the optical axis of the canvas. In the coordinates of camera $s\in\{A,B\}$, the point becomes
\begin{equation}\label{eq:supp_cam_point}
  \mathbf X^s=\mathbf R^s\mathbf X+\mathbf t^s=(X^s_x,X^s_y,X^s_z)^\top,
\end{equation}
with $(\mathbf R^A,\mathbf t^A)=(\mathbf I,\mathbf 0)$ and $(\mathbf R^B,\mathbf t^B)=(\mathbf R,\mathbf t)$. Photograph $s$ has the intrinsics
\begin{equation}\label{eq:supp_intrinsics}
  \mathbf K^s=\begin{pmatrix}f^s_x&0&p^s_x\\0&f^s_y&p^s_y\\0&0&1\end{pmatrix},
\end{equation}
with focal lengths $\mathbf f^s=(f^s_x,f^s_y)$ and principal point $\mathbf p^s=(p^s_x,p^s_y)$, and shows the point at the lookup
\begin{equation}\label{eq:supp_lookup}
  \begin{aligned}
    \mathbf u^s&=\pi(\mathbf K^s\mathbf X^s)\\
    &=\Big(f^s_x\frac{X^s_x}{X^s_z}+p^s_x,\;f^s_y\frac{X^s_y}{X^s_z}+p^s_y\Big),
  \end{aligned}
\end{equation}
which is Eq.~\eqref{eq:back_proj} of the main paper. Sampling photograph $s$ there gives the canvas value $I^s(\mathbf u^s)$, which is used wherever the point is visible to camera $s$ (Sec.~\ref{sec:supp_render}).

\paragraph{Center weight.}
The center weight decides where each pixel is seen from. Where $w=0$, the pixel's center is that of camera A, so $\mathbf X=D\,\mathbf r$ and
\begin{equation}\label{eq:supp_homography}
  \begin{aligned}
    \mathbf u^A&=\pi\big(D\,\mathbf K^A(\mathbf R^{1/2})^\top(\mathbf K^A)^{-1}\tilde{\mathbf x}\big)\\
    &=\pi\big(\mathbf K^A(\mathbf R^{1/2})^\top(\mathbf K^A)^{-1}\tilde{\mathbf x}\big),
  \end{aligned}
\end{equation}
since $\pi$ discards the scale $D$. Where $w=1$, the center is that of camera B, $\mathbf R\mathbf c^B+\mathbf t=\mathbf 0$, so $\mathbf X^B=D\,\mathbf R\mathbf r$ and likewise $\mathbf u^B=\pi\big(\mathbf K^B\mathbf R(\mathbf R^{1/2})^\top(\mathbf K^A)^{-1}\tilde{\mathbf x}\big)$. In both cases the lookup is a homography of $\mathbf x$ that does not involve the depth, so the pixel neither reveals surfaces that the camera did not observe nor moves with errors of the depth. The center weight is therefore 0 over the region that only camera A covers and 1 over the region that only camera B covers, and rises linearly across the overlap, where both cameras observe the scene, along a direction $\mathbf n$:
\begin{equation}\label{eq:supp_weight}
  w(\mathbf x)=\operatorname{clip}\!\Big(\frac{\mathbf n^\top\mathbf x-\tau^0}{\tau^1-\tau^0},\,0,\,1\Big),
\end{equation}
which is Eq.~\eqref{eq:center_weight} of the main paper. As these regions depend on the canvas itself, we measure them on an auxiliary canvas with the same pixel grid and orientation but a single center at the midpoint $\tfrac12\mathbf c^B$. The 3D points of both views are projected onto it and merged by a z-buffer, and each pixel's surface point is projected into both photographs; a camera covers the pixel when the point falls inside its frame and in front of it. The direction $\mathbf n$ joins the centroids of the two regions that one camera covers alone, and $\tau^0$ and $\tau^1$ are the smallest and largest $\mathbf n^\top\mathbf x$ over the overlap, which is widened to 250 pixels about its middle when it is narrower, so that the center does not jump across a narrow overlap. If the two cameras do not overlap on the canvas, $\tau^0$ and $\tau^1$ are the positions of the two centroids along $\mathbf n$, and if a camera covers no region alone, the canvas has a single center at the midpoint, $w\equiv0.5$.

\paragraph{From ideal to practice.}
Under ideal geometry, the two lookups $\mathbf u^A(\mathbf x)$ and $\mathbf u^B(\mathbf x)$ are projections of the same point $\mathbf X(\mathbf x)$, and where this point is visible to both cameras, both photographs show it there. Under brightness constancy, $I^A(\mathbf u^A(\mathbf x))=I^B(\mathbf u^B(\mathbf x))$, so the canvas value does not depend on which photograph it is taken from, nor on how the two are blended, and no ghost, \ie, two different scene points at the same canvas pixel, can appear. In practice, the canvas is built from the priors (Sec.~\ref{sec:supp_render}), whose errors break this agreement; SGCF corrects them through the lookups of Eq.~\eqref{eq:supp_lookup} (Sec.~\ref{sec:supp_basis}).

\subsection{Projection onto MPSC}
\label{sec:supp_projection}
Sec.~\ref{sec:supp_mpsc} describes how the stitched frame is rendered through the canvas under ideal geometry, where the depth $D$ of the surface is known at every canvas pixel. In practice, the scene is available only as the 3D points of the priors, which do not lie on the pixel grid of the canvas. We therefore first find, for each 3D point $\mathbf X$, the canvas pixel $\mathbf x$ on which it lands, and build the canvas depth from these landings. By Eqs.~\eqref{eq:supp_ray} and~\eqref{eq:supp_point}, a point $\mathbf X$ shown by pixel $\mathbf x$ satisfies $\mathbf R^{1/2}\big(\mathbf X-\mathbf c(\mathbf x)\big)=D(\mathbf x)\,(\mathbf K^A)^{-1}\tilde{\mathbf x}$, so that
\begin{equation}\label{eq:supp_landing}
  \begin{aligned}
    \mathbf x&=\pi\big(\mathbf K^A\mathbf R^{1/2}(\mathbf X-\mathbf c(\mathbf x))\big),\\
    \mathbf c(\mathbf x)&=w(\mathbf x)\,\mathbf c^B.
  \end{aligned}
\end{equation}
As the center $\mathbf c(\mathbf x)$ depends on the pixel itself, this equation has no closed-form solution. We solve it by a damped fixed-point iteration, in which $\mathbf x_i$ and $\mathbf c_i$ are the estimates of the pixel and its center. Starting from the midpoint of the baseline, $\mathbf c_0=\tfrac12\mathbf c^B$, it alternates between projecting the point from the current center and moving the center halfway toward that of the pixel it lands on,
\begin{equation}\label{eq:supp_iteration}
  \begin{aligned}
    \mathbf x_i&=\pi\big(\mathbf K^A\mathbf R^{1/2}(\mathbf X-\mathbf c_i)\big),\\
    \mathbf c_{i+1}&=\tfrac12\,\mathbf c_i+\tfrac12\,\mathbf c(\mathbf x_i),
  \end{aligned}
\end{equation}
for 12 iterations, with $w$ read at the nearest pixel. The landings of the 3D points of both views are then merged into the canvas depth by a z-buffer (Sec.~\ref{sec:supp_render}).

After the cascade, the canvas is moved to the corrected cameras: its rays take the orientation halfway between them, and its centers lie on the baseline between their centers, at the same center weights as before. The surface itself does not move, but each pixel now looks at it along a different ray, so its depth is found again as that of the first surface point along this ray (Eq.~\eqref{eq:supp_point}). As the surface is stored as the depth on the canvas before the move, this intersection has no closed form either; it is found by six fixed-point iterations along the ray, followed by one differentiable step, so that the image error of the rendered frame reaches the canvas depth.
\subsection{Geometry Parameterization and Jacobian}
\label{sec:supp_basis}
At every stage of the cascade, the encoder $\mathcal E$ answers with a canvas displacement $\mathbf e^k$, and the decoder $\mathcal G$ turns this answer into a step $\Delta\mathbf q$ of the unknowns (Sec.~\ref{sec:sgc} of the main paper). To do so, $\mathcal G$ needs to know how a change of each unknown moves the two photographs against each other on the canvas. This movement is the column $\mathbf M_j$ of the Jacobian in Eq.~\eqref{eq:motion_basis} of the main paper. To first order, the movements of a step add up, so the step that aligns the two photographs satisfies
\begin{equation}\label{eq:supp_linear}
  \mathbf e^k\approx\sum_j\mathbf M_j\,\Delta q_j.
\end{equation}

\paragraph{Unknowns.}
The unknowns $\mathbf q$ comprise seven camera unknowns shared by the whole canvas and two depth unknowns per cell of a grid with 32-pixel spacing. Camera A is the reference, so the camera unknowns act on the pose of camera B relative to A,
\begin{equation}\label{eq:supp_pose}
  \mathbf T=\begin{pmatrix}\mathbf R&\mathbf t\\\mathbf 0^\top&1\end{pmatrix},
\end{equation}
and on the focal lengths. Scaling $\mathbf t$ and the depth by the same factor leaves both photographs unchanged, so the length of $\mathbf t$ cannot be observed and is held at its prior value. What remains of $\mathbf t$ is its direction, a point on a sphere with two degrees of freedom: $t_1$ and $t_2$ move $\mathbf t$ along two unit vectors $\mathbf u_1$ and $\mathbf u_2$ that are orthogonal to $\mathbf t$ and to each other, \ie, tangent to this sphere. Together with a rotation $\boldsymbol\omega=(R_x,R_y,R_z)$ about the axes of camera B, they update the pose as
\begin{equation}\label{eq:supp_pose_step}
  \mathbf T\leftarrow\exp\!\begin{pmatrix}[\boldsymbol\omega]_\times&\mathbf U(t_1,t_2)^\top\\\mathbf 0^\top&0\end{pmatrix}\mathbf T,
\end{equation}
where $[\boldsymbol\omega]_\times$ is the matrix of the cross product, $[\boldsymbol\omega]_\times\mathbf v=\boldsymbol\omega\times\mathbf v$, $\mathbf U=[\mathbf u_1,\mathbf u_2]$, and the matrix exponential turns the rotation and the shift into a rigid motion. Afterwards, $\mathbf t$ is rescaled to its prior length. The focal scale $f$ and the focal ratio $\kappa$ are added to the log focal lengths of Eq.~\eqref{eq:supp_intrinsics},
\begin{equation}\label{eq:supp_focal_step}
  \begin{aligned}
    \log\mathbf f^A&\leftarrow\log\mathbf f^A+f,\\
    \log\mathbf f^B&\leftarrow\log\mathbf f^B+f+\kappa,
  \end{aligned}
\end{equation}
so that $f$ multiplies the focal lengths of both cameras by $e^f$ and $\kappa$ those of camera B by a further $e^\kappa$; the principal points stay at their priors.

The depth is corrected on the canvas. Each cell $c$ of the grid holds an offset $a_c$ and a gain $\gamma_c$, which are interpolated to the pixels with bilinear weights $\beta_c$,
\begin{equation}\label{eq:supp_interp}
  a(\mathbf x)=\sum_c\beta_c(\mathbf x)\,a_c,\qquad
  \gamma(\mathbf x)=\sum_c\beta_c(\mathbf x)\,\gamma_c,
\end{equation}
and define the canvas depth $D$ of Eq.~\eqref{eq:supp_point} as
\begin{equation}\label{eq:supp_depth}
  \log D(\mathbf x)=\log D^0(\mathbf x)+a(\mathbf x)+\big(\gamma(\mathbf x)-1\big)\,\rho(\mathbf x),
\end{equation}
where $D^0$ is the prior canvas depth (Sec.~\ref{sec:supp_projection}) and $\rho$ its detail finer than a cell, \ie, $\log D^0$ minus its per-cell mean, interpolated in the same way. The offset shifts the log depth smoothly from cell to cell and therefore cannot follow single-pixel noise, while the gain strengthens ($\gamma>1$) or flattens ($\gamma<1$) the detail that the prior already has; $a=0$ and $\gamma=1$ give the prior. As the overall scale is fixed by the length of $\mathbf t$, the mean of $a$ over the canvas is removed.

\paragraph{Jacobian.}
For unknown $q_j$, the column of the Jacobian is
\begin{equation}\label{eq:supp_basis}
  \mathbf M_j=\Big(\frac{\partial\mathbf u^B}{\partial\mathbf x}\Big)^{-1}\frac{\partial\mathbf u^B}{\partial q_j}-\Big(\frac{\partial\mathbf u^A}{\partial\mathbf x}\Big)^{-1}\frac{\partial\mathbf u^A}{\partial q_j},
\end{equation}
where $\partial\mathbf u^s/\partial q_j$ and $\partial\mathbf u^s/\partial\mathbf x$ are the derivatives of the lookup of photograph $s$ with respect to the unknown and to the canvas pixel.

The unknowns enter the lookup $\mathbf u^s=\pi(\mathbf K^s\mathbf X^s)$ of Eq.~\eqref{eq:supp_lookup} through the point $\mathbf X^s$ and the focal lengths $\mathbf f^s$ of $\mathbf K^s$ (Eq.~\eqref{eq:supp_intrinsics}). Differentiating its components,
\begin{equation}\label{eq:supp_lookup_xy}
  u^s_x=f^s_x\frac{X^s_x}{X^s_z}+p^s_x,\qquad
  u^s_y=f^s_y\frac{X^s_y}{X^s_z}+p^s_y,
\end{equation}
with respect to the coordinates of the point yields the move of the lookup per unit move of the point,
\begin{equation}\label{eq:supp_proj_jac}
  \frac{\partial\mathbf u^s}{\partial\mathbf X^s}=\frac{1}{X^s_z}\begin{pmatrix}f^s_x&0&-f^s_xX^s_x/X^s_z\\0&f^s_y&-f^s_yX^s_y/X^s_z\end{pmatrix},
\end{equation}
and, since $\mathbf X^s=\mathbf R^s\mathbf X+\mathbf t^s$ (Eq.~\eqref{eq:supp_cam_point}), the chain rule gives the same for the world point,
\begin{equation}\label{eq:supp_world_jac}
  \frac{\partial\mathbf u^s}{\partial\mathbf X}=\frac{\partial\mathbf u^s}{\partial\mathbf X^s}\,\mathbf R^s.
\end{equation}
With respect to the log focal lengths, Eq.~\eqref{eq:supp_lookup_xy} gives
\begin{equation}\label{eq:supp_focal_partial}
  \frac{\partial u^s_x}{\partial\log f^s_x}=f^s_x\frac{\partial u^s_x}{\partial f^s_x}=f^s_x\frac{X^s_x}{X^s_z}=u^s_x-p^s_x,
\end{equation}
and likewise for $u^s_y$, hence
\begin{equation}\label{eq:supp_focal_jac}
  \frac{\partial\mathbf u^s}{\partial\log\mathbf f^s}=\mathbf u^s-\mathbf p^s,
\end{equation}
\ie, a longer focal length magnifies the photograph about its principal point $\mathbf p^s=(p^s_x,p^s_y)$.

For the pose, the lookup of photograph B depends on $(\mathbf R,\mathbf t)$ through the point $\mathbf X^B=\mathbf R\mathbf X+\mathbf t$. For a small step, the exponential in Eq.~\eqref{eq:supp_pose_step} is the identity plus its argument, so that $\mathbf R\leftarrow\mathbf R+[\boldsymbol\omega]_\times\mathbf R$ and $\mathbf t\leftarrow\mathbf t+[\boldsymbol\omega]_\times\mathbf t+\mathbf U(t_1,t_2)^\top$, and the point becomes
\begin{equation}\label{eq:supp_pose_lin}
  \mathbf X^B\mapsto\mathbf X^B+\boldsymbol\omega\times\mathbf X^B+\mathbf U(t_1,t_2)^\top,
\end{equation}
\ie, the rotation turns it about the center of camera B, and $(t_1,t_2)$ shift it along $\mathbf u_1$ and $\mathbf u_2$. The rescaling of $\mathbf t$ does not change this to first order, since $[\boldsymbol\omega]_\times\mathbf t$ and $\mathbf U(t_1,t_2)^\top$ are orthogonal to $\mathbf t$ and thus do not change its length. Writing $\boldsymbol\omega\times\mathbf X^B=-[\mathbf X^B]_\times\boldsymbol\omega$,
\begin{equation}\label{eq:supp_pose_partials}
  \frac{\partial\mathbf X^B}{\partial\boldsymbol\omega}=-[\mathbf X^B]_\times,\qquad
  \frac{\partial\mathbf X^B}{\partial(t_1,t_2)}=\mathbf U,
\end{equation}
and multiplying by Eq.~\eqref{eq:supp_proj_jac} gives
\begin{equation}\label{eq:supp_move_pose}
  \begin{aligned}
    \frac{\partial\mathbf u^B}{\partial\boldsymbol\omega}&=-\frac{\partial\mathbf u^B}{\partial\mathbf X^B}\,[\mathbf X^B]_\times,\\
    \frac{\partial\mathbf u^B}{\partial(t_1,t_2)}&=\frac{\partial\mathbf u^B}{\partial\mathbf X^B}\,\mathbf U.
  \end{aligned}
\end{equation}
The lookup of photograph A does not move with the pose: $\mathbf X^A=\mathbf X$, and the world point shown by a canvas pixel stays the same, as the canvas is fixed during the cascade (Sec.~\ref{sec:supp_projection}).

The focal ratio acts on camera B only, so by Eqs.~\eqref{eq:supp_focal_step} and~\eqref{eq:supp_focal_jac},
\begin{equation}\label{eq:supp_move_ratio}
  \frac{\partial\mathbf u^B}{\partial\kappa}=\mathbf u^B-\mathbf p^B,\qquad
  \frac{\partial\mathbf u^A}{\partial\kappa}=\mathbf 0.
\end{equation}
The focal scale acts on both cameras, which moves each lookup by $\mathbf u^s-\mathbf p^s$. It also changes the canvas, whose rays $\mathbf r=(\mathbf R^{1/2})^\top(\mathbf K^A)^{-1}\tilde{\mathbf x}$ are defined with $\mathbf K^A$ (Eq.~\eqref{eq:supp_ray}). In the frame of the canvas, the ray of pixel $\mathbf x$ is
\begin{equation}\label{eq:supp_ray_xy}
  (\mathbf K^A)^{-1}\tilde{\mathbf x}=\Big(\frac{x-p^A_x}{f^A_x},\,\frac{y-p^A_y}{f^A_y},\,1\Big)^{\!\top},
\end{equation}
and a longer focal length shrinks its first two components, turning the ray toward the optical axis. Per unit of $\log\mathbf f^A$, these two components change by minus themselves and the third does not change, so that
\begin{equation}\label{eq:supp_ray_focal}
  \frac{\partial\mathbf r}{\partial\log\mathbf f^A}=-(\mathbf R^{1/2})^\top\operatorname{diag}(1,1,0)\,(\mathbf K^A)^{-1}\tilde{\mathbf x}.
\end{equation}
The pixel keeps its center and its depth, so the point it shows (Eq.~\eqref{eq:supp_point}) moves by $D$ times this change, and the lookup by Eq.~\eqref{eq:supp_world_jac} times this move. Together,
\begin{equation}\label{eq:supp_move_focal}
  \frac{\partial\mathbf u^s}{\partial f}=(\mathbf u^s-\mathbf p^s)+D\,\frac{\partial\mathbf u^s}{\partial\mathbf X}\frac{\partial\mathbf r}{\partial\log\mathbf f^A}.
\end{equation}

A change of the depth moves the point that a pixel shows along its ray, $\partial\mathbf X/\partial\log D=D\,\mathbf r$ by Eq.~\eqref{eq:supp_point}, and by Eqs.~\eqref{eq:supp_interp} and~\eqref{eq:supp_depth}, the unknowns of a cell change the log depth at a pixel by
\begin{equation}\label{eq:supp_depth_partials}
  \frac{\partial\log D}{\partial a_c}=\beta_c,\qquad
  \frac{\partial\log D}{\partial\gamma_c}=\beta_c\,\rho.
\end{equation}
Multiplying by Eq.~\eqref{eq:supp_world_jac}, the lookups move by
\begin{equation}\label{eq:supp_move_depth}
  \begin{aligned}
    \frac{\partial\mathbf u^s}{\partial a_c}&=\frac{\partial\mathbf u^s}{\partial\mathbf X}\,D\,\mathbf r\,\beta_c,\\
    \frac{\partial\mathbf u^s}{\partial\gamma_c}&=\frac{\partial\mathbf u^s}{\partial\mathbf X}\,D\,\mathbf r\,\beta_c\,\rho.
  \end{aligned}
\end{equation}

All derivatives above are moves of a lookup inside photograph $s$, in the pixels of that photograph, whereas the answer is measured in canvas pixels: the scene point A shows at the canvas pixel $\mathbf x$ should appear in B at $\mathbf x+\mathbf e^k$ (Eq.~\eqref{eq:answer} of the main paper). Relating the two requires how far the lookup moves in photograph $s$ per canvas pixel,
\begin{equation}\label{eq:supp_lookup_canvas}
  \frac{\partial\mathbf u^s}{\partial\mathbf x}=\frac{\partial\mathbf u^s}{\partial\mathbf X}\frac{\partial\mathbf X}{\partial\mathbf x},
\end{equation}
where $\partial\mathbf X/\partial\mathbf x$ is how the shown point changes from one canvas pixel to the next. Applying the product rule to $\mathbf X(\mathbf x)=w(\mathbf x)\,\mathbf c^B+D(\mathbf x)\,\mathbf r(\mathbf x)$ (Eqs.~\eqref{eq:supp_ray} and~\eqref{eq:supp_point}),
\begin{equation}\label{eq:supp_point_canvas}
  \frac{\partial\mathbf X}{\partial\mathbf x}=\mathbf c^B\Big(\frac{\partial w}{\partial\mathbf x}\Big)^{\!\top}+D\,\frac{\partial\mathbf r}{\partial\mathbf x}+D\,\mathbf r\Big(\frac{\partial\log D}{\partial\mathbf x}\Big)^{\!\top}.
\end{equation}
The first term is the center moving along the baseline as the center weight changes, the second the ray turning, and the third the depth changing along the surface, with
\begin{equation}\label{eq:supp_canvas_partials}
  \frac{\partial w}{\partial\mathbf x}=\frac{\mathbf n}{\tau^1-\tau^0},\qquad
  \frac{\partial\mathbf r}{\partial\mathbf x}=(\mathbf R^{1/2})^\top(\mathbf K^A)^{-1}\begin{pmatrix}1&0\\0&1\\0&0\end{pmatrix}
\end{equation}
by Eqs.~\eqref{eq:supp_weight} and~\eqref{eq:supp_ray}; the first holds inside the transition of the center weight and is zero elsewhere.

To first order, a step $\boldsymbol\delta$ on the canvas moves the lookup of photograph $s$ by $(\partial\mathbf u^s/\partial\mathbf x)\,\boldsymbol\delta$. Conversely, the move $\partial\mathbf u^s/\partial q_j$ that a unit of $q_j$ causes is the one produced by the canvas step
\begin{equation}\label{eq:supp_shift_j}
  \boldsymbol\delta^s_j=\Big(\frac{\partial\mathbf u^s}{\partial\mathbf x}\Big)^{-1}\frac{\partial\mathbf u^s}{\partial q_j}.
\end{equation}
For instance, where one canvas pixel covers two pixels of the photograph, a lookup move of two photograph pixels is a step of one canvas pixel. After a unit change of $q_j$, photograph A is thus looked up as if at $\mathbf x+\boldsymbol\delta^A_j$ and photograph B as if at $\mathbf x+\boldsymbol\delta^B_j$, and the displacement of B relative to A, $\boldsymbol\delta^B_j-\boldsymbol\delta^A_j$, is $\mathbf M_j$ of Eq.~\eqref{eq:supp_basis}.

\paragraph{From the Jacobian to the step.}
As they stand, the columns $\mathbf M_j$ differ by orders of magnitude: one radian of rotation moves the canvas by a focal length, whereas a unit of log depth moves a cell by about its parallax. Every unknown is therefore measured in the canvas pixels it moves, so that all are compared on one scale. The camera unknowns are first expressed in fixed units that move the image by about one pixel, $1/\bar f$ for the rotation, $\tilde Z/\bar f$ for the translation direction, and 2 over the image width for $f$ and $\kappa$, where $\bar f$ is the geometric mean of the two prior focal lengths and $\tilde Z$ the median prior depth. Each unknown is then multiplied by the gain
\begin{equation}\label{eq:supp_gain}
  g_j=\frac{\mu_j}{\mu_j^2+\sigma_j^2},
\end{equation}
where $\mu_j$ is the root mean square of $|\mathbf M_j|$, over the overlap for a camera unknown and over its cell for a depth unknown, and $\sigma_j$ is a fixed damping. A well-observed unknown ($\mu_j\gg\sigma_j$) then moves the canvas by one pixel per unit, while the step of a barely observed one ($\mu_j\ll\sigma_j$), such as the depth of a cell without parallax, vanishes instead of amplifying noise.

On the normalized columns $g_j\mathbf M_j$, $\mathcal G$ compares $\mathbf e^k$ with each unknown, cell by cell. Over the pixels $\Omega_c$ of cell $c$ that lie in the overlap, the projection and the energy of unknown $j$ are
\begin{equation}\label{eq:supp_evidence}
  \begin{aligned}
    b_{c,j}&=\frac{1}{|\Omega_c|}\sum_{\mathbf x\in\Omega_c}\mathbf e^k(\mathbf x)^\top g_j\mathbf M_j(\mathbf x),\\
    h_{c,j}&=\frac{1}{|\Omega_c|}\sum_{\mathbf x\in\Omega_c}\big|g_j\mathbf M_j(\mathbf x)\big|^2.
  \end{aligned}
\end{equation}
The projection is large where the answer resembles the movement of unknown $j$, and the energy where this movement is strong, \ie, where the unknown is observable; their ratio $b_{c,j}/h_{c,j}$ is the step of unknown $j$ that, alone, best explains the answer in the cell. A single cell cannot separate the unknowns, since their movements resemble each other locally, and its answer may be unreliable, so the heads of $\mathcal G$ learn the step from this evidence over all cells. The pose head reads $b_{c,j}$ and $h_{c,j}$ of the five pose unknowns together with the mean answer of each cell, averaged over the cells with weights proportional to the trust and to the fraction of the cell that lies in the overlap. Each later head reads what the earlier steps leave of the answer,
\begin{equation}\label{eq:supp_remainder}
  \mathbf e^k-\sum_{j\in\mathcal J}\mathbf M_j\,\Delta q_j,
\end{equation}
where $\mathcal J$ holds the unknowns already predicted, the pose for the focal head and all seven camera unknowns for the depth head. The focal head reads the projection of this remainder onto its two columns, pooled in the same way, and the depth head reads, in every cell, its projection onto the cell's depth columns and their energy. The predicted step, rescaled by $g_j$ and the fixed units, is applied through Eqs.~\eqref{eq:supp_pose_step}, \eqref{eq:supp_focal_step} and~\eqref{eq:supp_depth} and gives the geometry of the next stage.

\subsection{Temporal Coupling Block}
\label{sec:supp_tcb}
GeoStitch processes a video in windows of three frames with the same network that stitches an image pair (Sec.~\ref{sec:supp_video}). Applied to each frame alone, this network leaves the quantities that a single frame observes poorly, notably the relative rotation of the two cameras, to the noise of that frame, which shows as a shake of the stitched video (Sec.~\ref{sec:video} of the main paper). The Temporal Coupling Block lets every frame read what its neighboring frames hold at the same point. It is inserted where the estimate of a frame is formed: after each encoder level of the encoder $\mathcal E$, which measures the misalignment of the two photographs on the canvas, and of the Offset Head, which predicts the residual per-pixel offset; on the per-cell features from which the decoder $\mathcal G$ derives the step of the cameras and the depth; and on the pose step that $\mathcal G$ predicts.

All blocks share one form. Let $\mathbf z_t$ be the quantity of frame $t$ at a point, \ie, a feature vector or the pose step, and $\mathbf z_{t'\to t}$ that of a neighboring frame $t'$ at the same point. The block gathers the differences to the neighbors by attention and adds a gated correction,
\begin{equation}\label{eq:supp_tcb}
  \begin{aligned}
    \mathbf m_t&=\sum_{t'\in\mathcal N(t)}\alpha_{tt'}\,\big(\mathbf z_{t'\to t}-\mathbf z_t\big),\\
    \mathbf z_t&\leftarrow\mathbf z_t+\mathbf W_o\big(\operatorname{sigmoid}(\mathbf W_g\mathbf z_t)\odot f(\mathbf m_t)\big).
  \end{aligned}
\end{equation}
Here $\mathcal N(t)$ holds the frames of the window adjacent to frame $t$. The attention weights $\alpha_{tt'}$ are computed from $\mathbf z_t$, the candidates and their time offsets $t'-t$, and are normalized over the neighbors and the frame itself, whose difference is zero, so that a frame can disregard its neighbors. The gate $\operatorname{sigmoid}(\mathbf W_g\mathbf z_t)$ selects how much of the message each channel takes; $\mathbf W_g$ and $\mathbf W_o$ are linear, and $f$ is a $3\times3$ convolution for the encoder features, an MLP for the per-cell features and the identity for the pose step. As the message $\mathbf m_t$ consists of differences, the correction vanishes where the neighbors agree with the frame.

The same point is the same scene point for the features. Let $\mathbf u^s_t(\mathbf x)$ be the lookup of frame $t$, \ie, the pixel of photograph $s\in\{A,B\}$ that the canvas pixel $\mathbf x$ shows, and $\phi^s_{t\to t'}$ the flow that RoMa provides between consecutive frames of camera $s$, which maps a pixel of photograph $s$ at frame $t$ to the pixel that shows the same scene point at frame $t'$. A canvas pixel $\mathbf x$ of frame $t$ corresponds to the canvas pixel $\mathbf x'$ of frame $t'$ with
\begin{equation}\label{eq:supp_same_point}
  \mathbf u^s_{t'}(\mathbf x')=\phi^s_{t\to t'}\big(\mathbf u^s_t(\mathbf x)\big),
\end{equation}
taken through photograph A where it shows the point and through photograph B otherwise, and $\mathbf z_{t'\to t}$ is the feature of frame $t'$ at $\mathbf x'$. The pose step belongs to the whole canvas rather than to a scene point, and its same point is the same camera pair: $\mathbf z_{t'\to t}$ is the pose that frame $t'$ reaches by its own step at this stage, expressed as a step from the current pose of frame $t$ in the unknowns of Sec.~\ref{sec:supp_basis}, so that the neighbors inform the directions that one frame observes poorly. The attention and the gate of this block read a global feature of each frame, the camera token of $\mathcal G$.

A single frame has no neighbors: $\mathcal N(t)$ is empty, the message is zero, and no correction is added. An image pair is thus a window of one frame, and one model serves both images and videos. $\mathbf W_o$ is initialized to zero, so that the video stage of training starts from the image model (Sec.~\ref{sec:supp_training}).
\subsection{Training Objective}
\label{sec:supp_objective}
SGCF is trained without ground truth. Wherever the geometry is right, the two photographs show the same content at every canvas pixel of the overlap $\Omega$, so how much they disagree there measures how wrong the geometry is. One image error $\mathcal L_{\mathrm{img}}$ measures this disagreement, and the objective applies it to every output of the model (Eq.~\eqref{eq:objective} of the main paper),
\begin{equation}\label{eq:supp_objective}
  \mathcal L=\sum_{k=0}^{4}\big(\mathcal L^k_{\mathrm{ans}}+\mathcal L^k_{\mathrm{geo}}\big)+\mathcal L_{\mathrm{pic}}+\mathcal R.
\end{equation}
The answer term $\mathcal L^k_{\mathrm{ans}}$ judges the answer $\mathbf e^k$ of stage $k$, the geometry term $\mathcal L^k_{\mathrm{geo}}$ the geometry $\theta^{k+1}$ that the stage updates to, and the picture term $\mathcal L_{\mathrm{pic}}$ the final lookups after the Offset Head. $\mathcal R$ holds the Offset Head's coarser answer terms and the regularizers, and videos add two terms across frames.

\paragraph{Image error.}
Let $\mathbf u^A$ and $\mathbf u^B$ be the lookups of a canvas pixel $\mathbf x$, so that the canvas shows $I^A(\mathbf u^A)$ and $I^B(\mathbf u^B)$ there. The image error compares the two over the overlap (Eq.~\eqref{eq:limg} of the main paper),
\begin{equation}\label{eq:supp_limg}
  \mathcal L_{\mathrm{img}}(\mathbf u^A,\mathbf u^B)=\frac{1}{2|\Omega|}\sum_{\mathbf x\in\Omega}\big(1-\operatorname{ZNCC}(\mathbf x)\big),
\end{equation}
where $\operatorname{ZNCC}(\mathbf x)$ is the zero-normalized cross-correlation of $I^A(\mathbf u^A)$ and $I^B(\mathbf u^B)$ in the $7\times7$ window around $\mathbf x$, robust to brightness and contrast changes; lookups leaving their photographs are penalized. The three terms of Eq.~\eqref{eq:supp_objective} differ in the lookups they compare (Eqs.~\eqref{eq:lans}--\eqref{eq:lpic} of the main paper). The answer term compares photograph A at its lookup under $\theta^k$ with photograph B at the lookup of the displaced pixel $\mathbf x+\mathbf e^k$, with the geometry frozen, so that only a better answer lowers it. The geometry term compares the two photographs at the lookups of the updated geometry $\theta^{k+1}$, and the picture term at the final lookups.

The image error is evaluated at several scales, on the two rendered photographs average-pooled by the scale, so that the same $7\times7$ window ranges from local detail to large parts of the canvas. The first four stages are judged at their own scales, 8, 8, 4 and 2, and the last stage and the final lookups at scales 1, 4 and 16 together.

\paragraph{Regularizers.}
Where the photographs have no texture, the image error does not determine the answers, and $\mathcal R$ regularizes them. Together with the Offset Head's coarser answer terms, it consists of six terms,
\begin{equation}\label{eq:supp_R}
  \begin{aligned}
    \mathcal R=\;&\mathcal L^{4}_{\mathrm{off}}+\mathcal L^{2}_{\mathrm{off}}+\sum_{\mathbf e}\big(\mathcal L_{\mathrm{sm}}(\mathbf e)+\mathcal L_{\mathrm{aff}}(\mathbf e)\big)\\
    &+\mathcal L_{\mathrm{ph}}+\mathcal L_{\mathrm{fo}}+\mathcal L_{\mathrm{fold}}.
  \end{aligned}
\end{equation}
The Offset Head predicts its offset from coarse to fine in three answers, at scales 4, 2 and 1. The last is judged by the picture term, and $\mathcal L^{4}_{\mathrm{off}}$ and $\mathcal L^{2}_{\mathrm{off}}$ judge the two coarser ones by the image error, as the answer term does for the cascade. The sum runs over every answer $\mathbf e$, the five of the cascade and the three of the Offset Head, each regularized by a smoothness term and a local-affine term,
\begin{equation}\label{eq:supp_reg}
  \begin{aligned}
    \mathcal L_{\mathrm{sm}}(\mathbf e)&=\frac{1}{|\Omega|}\sum_{\mathbf x\in\Omega}g(\mathbf x)\,\big\|\nabla^2\mathbf e(\mathbf x)\big\|,\\
    \mathcal L_{\mathrm{aff}}(\mathbf e)&=\frac{1}{|P|}\sum_{\mathbf x\in P}\big\|\mathbf e(\mathbf x)-\hat{\mathbf e}_P(\mathbf x)\big\|.
  \end{aligned}
\end{equation}
Here $\nabla^2\mathbf e$ denotes the second differences of the answer, and the weight $g\in[0,1]$ decays at image edges and is zero across discontinuities of the prior depth, so that an answer may change abruptly only there. $P$ is a small patch on one surface and $\hat{\mathbf e}_P$ the affine function of the position that fits the answer best over $P$; the term is averaged over patches drawn in the overlap and penalizes the part of an answer that would bend straight structures. The last three terms belong to the per-pixel layer that ends the Offset Head, which the two regularizers above do not cover: $\mathcal L_{\mathrm{ph}}$ is a photometric term, $\mathcal L_{\mathrm{fo}}$ a first-order smoothness term, and $\mathcal L_{\mathrm{fold}}$ a fold term that prevents the offset from folding the picture over itself.

\paragraph{Video terms.}
For videos, each output is also compared with the neighbors' photographs at the same scene points, and two terms are added (Sec.~\ref{sec:video} of the main paper). The same scene point is found through RoMa's flow between consecutive frames of each camera, where $\phi^s_{t\to t'}$ maps a pixel of photograph $s\in\{A,B\}$ at frame $t$ to frame $t'$. The comparison with the neighbors extends the image error to multiple frames: the flow maps the lookups of frame $t$ to frames $t-1$ and $t+1$, and the correlation in Eq.~\eqref{eq:supp_limg} is averaged over the frames in which the scene point is visible.

Between consecutive frames, the output can vary in two complementary ways: a relative displacement of the two photographs, which alters their correspondence, and a common displacement of both on the stitched frame, which preserves the correspondence but shakes the picture. The consistency term penalizes the former and the stability term the latter. With $\mathbf u^s_t$ the lookup of frame $t$ into photograph $s$ and $\mathbf x'$ the canvas pixel of frame $t+1$ that shows the same point of photograph A as $\mathbf x$, the consistency error
\begin{equation}\label{eq:supp_cons}
  \mathbf d_{\mathrm{cons}}(\mathbf x)=\phi^B_{t+1\to t}\big(\mathbf u^B_{t+1}(\mathbf x')\big)-\mathbf u^B_t(\mathbf x)
\end{equation}
vanishes when both frames assign this point the same correspondence in photograph B. With $\mathbf x^s_{t+1}$ the pixel of stitched frame $t+1$ that shows the same point of photograph $s$ as $\mathbf x$, the stability error is
\begin{equation}\label{eq:supp_stab}
  \begin{aligned}
    \mathbf d_{\mathrm{stab}}(\mathbf x)=\frac12\sum_{s\in\{A,B\}}\Big[&(\mathbf x^s_{t+1}-\mathbf x)\\
    &-\Big(\frac{\partial\mathbf u^s_t}{\partial\mathbf x}\Big)^{-1}\big(\phi^s_{t\to t+1}(\mathbf u^s_t)-\mathbf u^s_t\big)\Big],
  \end{aligned}
\end{equation}
\ie, the displacement of the content on the stitched frame minus its own motion in the photograph, expressed on the stitched frame through the derivative of the lookup (Sec.~\ref{sec:supp_basis}); the average over the two photographs retains their common displacement. Both errors are measured by the Charbonnier penalty $\psi(\mathbf d)=\sqrt{\|\mathbf d\|^2+\varepsilon^2}-\varepsilon$ with $\varepsilon=0.25$ pixels and averaged over the overlap,
\begin{equation}\label{eq:supp_video_terms}
  \begin{aligned}
    \mathcal L_{\mathrm{cons}}&=\frac{1}{|\Omega|}\sum_{\mathbf x\in\Omega}\psi\big(\mathbf d_{\mathrm{cons}}(\mathbf x)\big),\\
    \mathcal L_{\mathrm{stab}}&=\frac{1}{|\Omega|}\sum_{\mathbf x\in\Omega}\psi\big(\mathbf d_{\mathrm{stab}}(\mathbf x)\big),
  \end{aligned}
\end{equation}
where $\mathcal L_{\mathrm{cons}}$ is summed over the lookups of every output, \ie, the answers, the updated geometry of every stage and the final lookups, and $\mathcal L_{\mathrm{stab}}$ is evaluated on the final lookups. The objective of a video frame is
\begin{equation}\label{eq:supp_video_objective}
  \mathcal L_{\mathrm{video}}=\mathcal L+\lambda\big(\mathcal L_{\mathrm{cons}}+\mathcal L_{\mathrm{stab}}\big),
\end{equation}
with all weights given in Sec.~\ref{sec:supp_training}. For an image pair, the video terms vanish and the objective reduces to Eq.~\eqref{eq:supp_objective}.

\section{Implementation and Evaluation}
\label{sec:supp_impl}
\subsection{Rendering}
\label{sec:supp_render}
The canvas of Sec.~\ref{sec:supp_mpsc} is built with the prior cameras, and its depth from the prior 3D points projected onto it (Sec.~\ref{sec:supp_projection}). Holes within the $9\times9$ morphological closing of the hit pixels are filled with the nearest hit point, its depth measured along the hole pixel's own ray, and a $5\times5$ median filter removes isolated outliers.

Occlusion is found by a z-buffer in each photograph, giving each photograph a binary mask at canvas resolution that is 1 where the photograph sees the canvas point, \ie, where the point lands inside the photograph and is the nearest there. The overlap $\Omega$ is where both masks are 1; the image error is evaluated there, and each photograph is drawn only where its mask is 1. In the cascade, the in-frame test is updated at every stage while the occlusion is computed once from the priors; both are recomputed after the canvas is moved to the corrected cameras (Sec.~\ref{sec:supp_projection}).

The stitched frame is rendered on this moved canvas, cropped to the pixels that at least one photograph covers, with one crop shared by all frames of a video. Each photograph is drawn through its final lookups (Eq.~\eqref{eq:offset} of the main paper). In the overlap, the two photographs are blended linearly, with a weight rising from 0 to 1 along the direction from one photograph to the other and smoothed by a Gaussian of $\sigma=20$ pixels; beforehand, the second camera is matched in exposure by one gain per color channel for the whole video, the ratio of the two cameras' summed colors over their overlap in all frames.

\subsection{Training}
\label{sec:supp_training}
GeoStitch has 4.0M trainable parameters, 2.4M in the Consistency Encoder, Geometry Decoder and Offset Head and 1.6M in the Temporal Coupling Blocks, while DA3-Giant and RoMa~v2 stay frozen. Both training stages use AdamW with weight decay $10^{-5}$ and a learning rate of $10^{-4}$, constant after a 100-iteration linear warm-up, clip the gradient norm at 1.0, and process four samples per iteration, one on each of four RTX 3090 GPUs; every stage is recomputed in the backward pass to save memory. The image stage trains from scratch on the 10,440 pairs of UDIS-D for 50k iterations, and the video stage continues from it for 20k iterations, drawing StabStitch-D videos and UDIS-D pairs at a ratio of 1:2 (Sec.~\ref{sec:supp_video}). To make the cascade sensitive to small prior errors and robust to large ones, every image pair in both stages starts from perturbed priors. Each camera unknown (Sec.~\ref{sec:supp_basis}) is offset uniformly within $\pm a$ canvas pixels, with $a$ drawn per pair from $[0,24]$, and the log depth by a random field within $\pm a'$, with $a'$ drawn from $[0,0.2]$, that varies on a scale drawn between one cell and the whole canvas.

The terms of the objective (Sec.~\ref{sec:supp_objective}) are weighted to keep the data and video terms at the same order of magnitude, about 1 at the end of training. The answer, geometry and picture terms have weight 1, with the last stage and the final lookups judged at scales 1, 4 and 16 with weights 0.75, 0.2 and 0.05, and the video terms have weight $\lambda=0.07$. In $\mathcal R$, the two coarser answer terms of the Offset Head have weight 1, the smoothness and local-affine terms have weight 5, and the photometric, first-order smoothness and fold terms of the per-pixel layer have weights $e^{-4}$, $0.05\,e^{-4}$ and $10\,e^{-4}$.

\subsection{Video Training and Inference}
\label{sec:supp_video}
As in Sec.~\ref{sec:video} of the main paper, a video is processed by chains of three-frame windows that share one frame. The frames of a window are computed together, and each window after the first reads the records of its shared frame from the previous window and computes its two new frames. Every frame starts from the priors of DA3-Giant-1.1, which runs jointly on both streams over overlapping windows at 504 pixels, while GeoStitch itself works at the frames' own resolution ($360\times480$ on StabStitch-D). These priors are expressed relative to camera A and scaled by the frame's median depth, and the intrinsics are held fixed over a video at the median of the model's estimates on its first 16 frames, so that the focal step is not taken.

In training, two consecutive windows of a chain are run at a random position. The first is computed without gradient, and the second reads the shared frame from it and is trained on its two new frames with the video objective of Sec.~\ref{sec:supp_objective}. The DA3 windows cover the first 160 frames of each video with 40 frames and a 10-frame overlap; consecutive windows are aligned on a shared frame, and the correction is released linearly over the later window.

At inference, the chain runs over the whole video; the first window puts out all three of its frames and each later window its two new frames, so that every frame is computed once. The DA3 windows cover the whole video with 50 frames and a 20-frame overlap; consecutive windows are cross-faded over their shared frames, and the cameras of an outlier window, one that disagrees with both neighbors by more than three times the video's median disagreement, are replaced by those interpolated from its neighbors.

\paragraph{Multi-camera videos.}
With more than two cameras, DA3 runs jointly on all streams, giving their priors one frame and scale. The pairs to correct are the edges of the maximum spanning tree of the cameras' covisibility, \ie, the fraction of one camera's prior points that land in the other's image, averaged over both directions; the tree is rooted at the camera that shares the most and fixed over the video. Each edge runs the two-camera chain with the parent, at its corrected pose, as camera A, so that only the child is corrected and every camera is corrected once; the intrinsics follow the tree likewise. All cameras are rendered through one shared MPSC, oriented at the mean corrected rotation, whose per-pixel center averages the centers of the cameras that see the pixel, weighted by its distance to each camera's coverage boundary, with weights of 1 in a camera's own region and linear across a two-camera overlap. Each pixel takes the surface of a pair that sees it, preferably one whose two cameras both do, each pair's Offset Head runs on this canvas, and the cameras are blended along the tree.
\subsection{Datasets and Metrics}
\label{sec:supp_metrics}
All baselines on images and StabStitch-D are run with their official code and released weights at default settings, and every method is evaluated on its own output. On images, following~\cite{nie2026ropstitch,mei2026unistitch}, PSNR and SSIM are computed on the overlap of each method's output at its own resolution, which for GeoStitch is the set of canvas pixels where both masks of Sec.~\ref{sec:supp_render} are 1. We use the test split of UDIS-D and the 147 pairs of Classical-147. From IVSD, we take the visible-light images of its real scenes and pair consecutive images, giving 421 pairs. A method is averaged over the pairs on which it produces an output; DSFN, and UDIS++ on Classical-147, run at their own $512\times512$ test resolution, where the full-resolution output exceeds the GPU memory. PTIS and RISwMR are shown qualitatively only.

On StabStitch-D, we use the 20 official test pairs, grouped into the four categories as in the evaluation code of StabStitch++. PSNR and SSIM follow the evaluation of MViS: the second video is brought into the first video's frame through the stitched result, the two are compared on their overlap, and the scores are averaged over frames and videos. Stab.~\cite{nie2018dynamic} uses the implementation of MViS. Keypoints tracked by CoTracker3 in the input videos are mapped into each output, through our final lookups or the baselines' own warps, and every trajectory scores its straight-line distance over its length in fixed 40-frame segments, so that higher is more stable.

On MMCD, with 53 scenes of three to six handheld cameras, GV and Stab.\ are computed with the official metric code of MViS on the CoTracker3 keypoints provided with the dataset. As in MViS, the keypoints of every video are mapped into the frame of the first video; GV reports $1000\sqrt{\bar\sigma^2}$ over the image diagonal, where $\bar\sigma^2$ is the mean variance of the mapped positions of the keypoints visible in all videos. As our warps are not homographies, a keypoint is mapped by locating it in the stitched frame through the inverse of its video's lookup map, at the nearest valid pixel followed by one Newton step, and reading the first video's lookup there. Both metrics are averaged over the scenes on which a method stitches every frame, which Succ.\ counts, as in MViS.

\clearpage
\onecolumn
\section{Additional Qualitative Results}
\label{sec:supp_results}

\clearpage

\clearpage

\clearpage

\clearpage

\clearpage

\clearpage

\clearpage

\clearpage

\clearpage

